\pdfoutput=1
\documentclass[11pt]{article}
\usepackage[letterpaper,margin=1in]{geometry}
\usepackage[T1]{fontenc}
\usepackage{lmodern}
\usepackage{microtype}

\usepackage{amsmath,amssymb,amsfonts}
\usepackage{graphicx}
\usepackage{textcomp}
\usepackage{xcolor}
\usepackage{booktabs}
\usepackage{array}
\usepackage{url}
\usepackage{amsthm}
\usepackage{tabularx}
\usepackage{algorithm}
\usepackage{algorithmic}
\usepackage{etoolbox}

\newtheorem{theorem}{Theorem}
\newtheorem{lemma}{Lemma}
\newtheorem{proposition}{Proposition}
\newtheorem{corollary}{Corollary}
\theoremstyle{definition}
\newtheorem{definition}{Definition}
\newtheorem{assumption}{Assumption}
\theoremstyle{remark}

\usepackage{tikz}
\usetikzlibrary{arrows.meta}

\newcommand{\eps}{\varepsilon}

\usepackage[numbers,sort&compress]{natbib}

\usepackage{caption}
\DeclareCaptionFont{capsize}{\fontsize{10}{12}\selectfont}
\DeclareCaptionJustification{noshortend}{\parfillskip=0pt plus 0.7\linewidth}
\usepackage[colorlinks=true,allcolors=blue!45!black]{hyperref}

\makeatletter
\newcommand{\origfloatsizes}{%
  \def\normalsize{\@setfontsize{\normalsize}{10}{12pt}}%
  \def\small{\@setfontsize{\small}{9}{10pt}}%
  \def\footnotesize{\@setfontsize{\footnotesize}{8}{9pt}}%
  \def\scriptsize{\@setfontsize{\scriptsize}{7}{8pt}}%
  \def\tiny{\@setfontsize{\tiny}{5}{6pt}}%
  \normalsize}
\makeatother
\newif\ifinfloat
\AtBeginEnvironment{figure}{\origfloatsizes\infloattrue}
\AtBeginEnvironment{figure*}{\origfloatsizes\infloattrue}
\AtBeginEnvironment{table}{\origfloatsizes\infloattrue}
\AtBeginEnvironment{table*}{\origfloatsizes\infloattrue}

\newsavebox{\widetablebox}
\newsavebox{\widepicturebox}
\newcommand{\fittotextwidth}[1]{%
  \ifdim\wd#1>\linewidth
    \resizebox{\linewidth}{!}{\usebox{#1}}%
  \else
    \usebox{#1}%
  \fi}
\BeforeBeginEnvironment{tabular}{\ifinfloat\begin{lrbox}{\widetablebox}\fi}
\AfterEndEnvironment{tabular}{\ifinfloat\end{lrbox}\fittotextwidth{\widetablebox}\fi}
\BeforeBeginEnvironment{tikzpicture}{\ifinfloat\begin{lrbox}{\widepicturebox}\fi}
\AfterEndEnvironment{tikzpicture}{\ifinfloat\end{lrbox}\fittotextwidth{\widepicturebox}\fi}

\makeatletter
\patchcmd{\l@section}{\addvspace{1.0em \@plus\p@}}{\addvspace{0.25em \@plus\p@}}{}{\typeout{TOC PATCH FAILED}}
\makeatother

\makeatletter
\let\plain@section\section
\newcommand{\toc@starsection}[1]{\plain@section*{#1}\phantomsection\addcontentsline{toc}{section}{#1}}
\newcommand{\listunnumberedsections}{\renewcommand{\section}{\@ifstar{\toc@starsection}{\plain@section}}}
\makeatother

\makeatletter
\DeclareRobustCommand{\toappearnote}{\begingroup\renewcommand{\thefootnote}{}%
  \footnotetext{To appear at the IEEE Conference on Secure and Trustworthy Machine Learning (SaTML), 2027.}%
  \endgroup}
\gdef\@thanks{\toappearnote}
\makeatother

\title{Certified Deep Large-Margin SVDD for Robust Anomaly Detection}

\author{Alireza Dastmalchi Saei%
\thanks{Computer Engineering Department, Bilkent University, Ankara, Turkey.\newline \indent \indent \texttt{\{dastmalchi, m.mahmoody\}@bilkent.edu.tr}}
\and Mohammad Mahmoody\footnotemark[1]}

\date{December 2026}

\begin{document}

\maketitle

\begin{abstract}

Anomaly and novelty detectors are often deployed in settings where accidental input perturbations can have costly consequences. This becomes even more challenging when the perturbations are intentional and of a ``worst-case'' nature. We develop worst-case robustness certification for Deep Large-Margin Support Vector Data Description (DLM-SVDD), which scores an input by its squared distance from a learned center in a kernel feature space. We certify the existing DLM-SVDD scoring and decision rule, and we add a training objective that targets the certified AUROC and gives a small further gain. To the best of our knowledge, our work is \emph{the first deterministic robustness certification of a sphere-based detector for semi-supervised anomaly detection}, where a small number of labeled anomalies are used during training. In particular, by combining the geometry behind the decision-making of DLM-SVDD with a certified bound on how much the input representation can move under input perturbations, we compute, for each input, a radius within which its prediction is guaranteed to remain unchanged. We also extend the guarantee from individual predictions to the overall ranking of normal and anomalous samples, and analyze how tight the certificates are. Experiments on Fashion-MNIST, CIFAR-10, and CIFAR-100 show that certified DLM-SVDD gives higher certified AUROC than  the certified one-class detector OCSDF and a semi-supervised variant of it on CIFAR-10 and CIFAR-100, and matches the semi-supervised variant on Fashion-MNIST. Certified DLM-SVDD also gives higher certified AUROC than post-hoc median smoothing on all three datasets.

\end{abstract}

\newpage
\enlargethispage{2\baselineskip}
\tableofcontents
\newpage
\listunnumberedsections

\section{Introduction}
\label{sec:introduction}

Novelty and anomaly detectors are currently being used in a wide range of sensitive areas, from lesion detection in medical scans \cite{schlegl2017anogan} to industrial defect inspection \cite{bergmann2019mvtec}, biometric identification \cite{nikisins2018pad}, and network intrusion monitoring \cite{mirsky2018kitsune}. In many of these settings, a human cannot review every input, so the detector decides which inputs receive attention. Because the stakes are high, some of these settings attract people who deliberately try to beat the detector \cite{biggio2018wild, finlayson2019adversarial}. An attacker can alter whatever the detector looks at, either to slip an anomaly past it undetected or to trigger a false alarm and overwhelm the process built to respond to one \cite{goodge2020apae, azizmalayeri2022robust}. The same kind of change can also happen with no attacker at all, from sensor noise, compression, or everyday capture and storage. Good performance on a clean test set therefore says nothing about how a detector behaves once its inputs are perturbed, so the detector must also stay correct under such perturbations.

The usual way to check whether a detector holds up under this kind of change
is to attack it and search for a perturbation that flips its decision. This is useful, but a failed attack does not show that the detector is safe, only that this particular attack did not work, and a stronger one might still succeed \cite{athalye2018obfuscated}. What is needed instead is a certificate, a guarantee that no perturbation up to a certain size can change the decision on a given input, however that perturbation is found.

{\em Our Setting.} Our focus is the semi-supervised anomaly detection setting, where normal training data are available together with only a small number of labeled anomalies. This differs from standard supervised classification, where examples of every class are available during training and robustness has been studied extensively. This setting is also closer to many real-world applications, where anomalous examples are rare and the available labeled anomalies cannot cover every abnormal condition that may occur at deployment. We study image inputs and $\ell_2$-bounded perturbations, as a first step toward these applications.

Some existing methods try to solve this problem, but each comes with its own limitations. Certified out-of-distribution detectors \cite{bitterwolf2020good, meinke2022prood} use interval bound propagation \cite{gowal2018ibp} to bound how far a classifier's confidence can move within a small input neighborhood. These methods provide a real guarantee, but they are built for classifiers with many labeled classes, not for settings with one class and very few anomalies. Randomized smoothing \cite{lecuyer2019dp, cohen2019smoothing} takes a different approach. It can certify almost any model by evaluating it under random noise, but the guarantee holds only with high probability and needs thousands of evaluations per input. Median smoothing \cite{chiang2020median} extends it from class labels to real-valued outputs such as anomaly scores. The added noise can also wash out the small details that distinguish an anomaly from normal data. OCSDF \cite{bethune2023ocsdf} is the closest match. It certifies a one-class detector directly by training a network whose output is itself the anomaly score and is constrained to be 1-Lipschitz, so that the score changes by at most as much as the input. Its certificate therefore follows directly from the score, but the whole detector must be learned as a single 1-Lipschitz network, trained only on normal data and synthetic negatives.

These limitations suggest a different starting point, an accurate detector whose decision has a simple geometry. DLM-SVDD \cite{saei2026dlmsvdd} is such a detector. It learns from normal data together with a small pool of labeled anomalies and is among the strongest reported detectors on one-class benchmarks, outperforming Deep SAD with the same supervision \cite{saei2026dlmsvdd}. It scores an input by its distance to a learned center, with an explicit boundary separating normal from anomalous. Unlike OCSDF, its score need not be 1-Lipschitz. Only the encoder needs a Lipschitz bound, a limit on how much its features can change when the input changes, so certification replaces a standard encoder such as ResNet-50 with a Lipschitz-constrained one while the scoring and decision rule of DLM-SVDD stay unchanged. The detector we certify therefore differs from the original DLM-SVDD in its encoder, and we refer to it as certified DLM-SVDD. This raises the question we answer in this paper, namely whether that boundary can be certified directly, and if so, how strong a guarantee it can provide.

{\em Contributions.} This paper makes four contributions.
\begin{itemize}
\item We certify the decision rule of DLM-SVDD directly, without introducing a new scoring function. For each input, the certificate gives a radius within which no perturbation can change the decision, covering both evasion, where an anomaly slips through, and false alarms on normal inputs. The only part that depends on the network is a bound on the encoder. We also give a per-input version of this bound. It matters when the final normalization layer of the encoder makes the bound that is shared by all inputs loose (Section~\ref{subsec:exp-steps}). The geometry of the RBF kernel tightens the certificate slightly further. Because the bound limits how far the score itself can move, it also gives a certified AUROC, a lower bound on the area under the receiver operating characteristic curve (AUROC) that any attacker within a given budget can force (Section~\ref{sec:method}).
\item We provide a tightness analysis of the certificate. Two complementary minimum-norm attacks give an upper bound on the true robustness radius of each input, which lets us test the certificate for soundness and measure how close it comes to the attack-found radius. We also locate where the remaining gap arises, both across the steps of the certificate and between the encoder bound and the kernel geometry (Sections~\ref{subsec:exp-soundness} and~\ref{subsec:exp-steps}, Table~\ref{tab:routes}).
\item We study which certifiable encoders make the certificate useful. Comparing five Lipschitz-constrained constructions, we show that a valid bound is not enough by itself, since an encoder can satisfy its bound but shrink the differences between inputs, and its certified AUROC is below that of the others at every budget. We also propose a training loss that directly targets certified AUROC, and we find that it adds a small gain (significant on Fashion-MNIST) at no cost in clean accuracy, while the choice of encoder matters more (Sections~\ref{subsec:exp-backbones} and~\ref{subsec:exp-loss}, Tables~\ref{tab:backbones} and~\ref{tab:loss}).
\item In the same semi-supervised setting, we compare certified DLM-SVDD, by both certified AUROC and certified radius, with OCSDF in its original form, with a variant we construct by giving it the same labeled anomalies, with a certified binary classifier, and with median smoothing applied to an unconstrained detector. Certified DLM-SVDD gives the highest certified AUROC on CIFAR-10 and CIFAR-100, and matches OCSDF with labeled anomalies on the simpler Fashion-MNIST data. Median smoothing loses much of the detector's accuracy and yields smaller certified radii than certified DLM-SVDD on all three datasets (Section~\ref{subsec:exp-baselines}, Table~\ref{tab:baselines}).
\end{itemize}

{\em Paper Organization.} The rest of the paper is organized as follows. Section~\ref{sec:related} reviews related work and gives the background on DLM-SVDD, Section~\ref{sec:threat} defines the threat model and the security properties we certify, Section~\ref{sec:method} derives the certificate for DLM-SVDD, Section~\ref{sec:experiments} evaluates it, Section~\ref{sec:discussion} discusses its limitations, and Section~\ref{sec:conclusion} concludes.

\section{Related Work and Background}
\label{sec:related}

Our work connects two lines of research, deep one-class and semi-supervised anomaly detection and certified robustness to worst-case input perturbations, which meet in recent work on certified anomaly and out-of-distribution detection \cite{bitterwolf2020good, meinke2022prood, bethune2023ocsdf, cao2024advrad}. We review both and then describe DLM-SVDD in the detail needed for the rest of the paper.

\subsection{From Data Description to Deep Large-Margin Detectors}
\label{subsec:rw-detectors}

Support Vector Data Description (SVDD) \cite{tax2004svdd} introduced a simple geometric idea for anomaly detection. It encloses normal data in the smallest hypersphere in a kernel feature space and encourages available labeled anomalies to lie outside it. Deep SVDD kept the sphere but replaced the fixed kernel features with a learned encoder that maps normal data close to the hypersphere center \cite{ruff2018deepsvdd}, and Deep SAD brought back the labeled anomalies by pushing them away from that center during training \cite{ruff2020deepsad}. Deep SVDD and Deep SAD are both organized around compactness, and neither learns a margin that separates normal data from anomalies.

Much of the later progress in deep anomaly detection came from better representations instead, through synthetic negatives generated near the normal data \cite{goyal2020drocc}, adapted pretrained features \cite{reiss2021panda, reiss2023msc}, contrastive self-supervision \cite{tack2020csi}, and exposure to auxiliary outlier data \cite{hendrycks2019oe}. A separate line kept the kernel sphere and made its boundary more explicit. $\ell_p$-SVDD generalized the linear slack penalty of SVDD to an $\ell_p$-norm penalty with $p\ge1$, which gives more weight to large violations as $p$ grows and controls the sparsity of the support vectors \cite{arashloo2003lpnormsvdd}, and large-margin $\ell_p$-SVDD added an inner boundary for normal samples and an outer boundary for anomalies, separated by a margin that also controls its generalization bound \cite{arashloo2024lpsvdd}. DLM-SVDD carries this large-margin sphere into deep learning by learning the encoder together with it \cite{saei2026dlmsvdd}, and Section~\ref{subsec:bg-dlmsvdd} describes it in detail.

\subsection{From Attacking Detectors to Certifying Them}
\label{subsec:rw-robustness}

Research on the robustness of detectors starts from the observation that a detector can be made to fail on purpose. Early work attacked autoencoder-based detectors through their reconstruction error and defended them with projection or adversarial training \cite{goodge2020apae, lo2022pls, salehi2021arae}, and later work did the same for out-of-distribution detection with informative outliers, adversarially trained discriminators, and joint robust objectives \cite{chen2021atom, azizmalayeri2022robust, mirzaei2024rodeo, keenan2025halo, patel2025zarnd}. Two lessons from this work matter here. When training uses only normal data, adversarial training cannot harden the evasion direction, because there are no anomalies to perturb \cite{cao2024advrad}. In addition, defenses that looked robust have often lost   robustness under stronger attacks \cite{athalye2018obfuscated, azizmalayeri2022robust, tramer2020adaptive, lorenz2024definition}, since a failed attack says nothing about the attacks that were not tried \cite{carlini2019evaluating}. Certification closes this gap with a guarantee that holds for every perturbation up to a given size.

The first certified detectors used interval bound propagation \cite{gowal2018ibp}, which tracks how far each layer's output can move inside a small input neighborhood. GOOD trains a classifier so that this bound keeps its confidence low around out-of-distribution inputs \cite{bitterwolf2020good}, and ProoD reduces the accuracy cost by certifying only a small separate discriminator \cite{meinke2022prood}. Both certify only the out-of-distribution side in the $\ell_\infty$ norm, and both require a labeled multi-class task with an auxiliary out-of-distribution dataset, which the one-class setting with a few labeled anomalies does not provide.

Randomized smoothing avoids bounding the network altogether. It certifies the behavior of a model under Gaussian noise added to the input \cite{lecuyer2019dp, cohen2019smoothing}, and median smoothing extends this from class labels to real-valued scores \cite{chiang2020median}. This has made smoothing a popular route to certified detection \cite{kopetzki2021dbu, franco2023dds, cao2024advrad}, including for intrusion detectors \cite{huang2024nids} and, through a deterministic chunk-based variant, for malware detectors \cite{gibert2024malware}. For Gaussian smoothing, however, the guarantee holds only with high probability, each certified input needs many noisy forward passes, and the noise needed for the certificate can wash out the small details that distinguish an anomaly from normal data. Training the base model for the smoothed setting reduces this loss \cite{salman2019smoothadv}, but the guarantee remains probabilistic.

A third route bounds the sensitivity of the model directly. If a score changes by at most $L$ times the size of an input change, then its distance from the decision threshold divided by $L$ is a certified radius \cite{hein2017lipschitz, tsuzuku2018margin, leino2021gloro}, and much work has therefore gone into layers that are Lipschitz by construction \cite{anil2019groupsort, trockman2021cayley, singla2021soc, xu2022lot, lai2025bro, prach2022aol, meunier2022cpl, araujo2023sdplip}. OCSDF brings this route to one-class detection by training a 1-Lipschitz network to approximate the signed distance to the boundary of normal data, so that the score itself is the certificate, and it introduced certified AUROC \cite{bethune2023ocsdf}. Our work follows this route, but instead of learning a new score, it certifies the decision of an existing detector, DLM-SVDD, whose score is already a distance to an explicit sphere, and it keeps the labeled anomalies that DLM-SVDD is trained with. This argument is the first step of our certificate. We add the kernel steps after it, and we replace the normalization of DLM-SVDD with one that has a floor.

\subsection{Background on DLM-SVDD}
\label{subsec:bg-dlmsvdd}

Since DLM-SVDD is central to our study, we describe it here in the detail the rest of the paper needs. DLM-SVDD has two parts, an encoder and a kernel boundary. The encoder $\phi_\omega$ is a convolutional network with parameters $\omega$ that maps an input $x$, such as an image, to a feature vector $z=\phi_\omega(x)\in\mathbb R^{d_z}$, and normalizes it to unit length. The boundary is then drawn around these feature vectors with the help of a kernel.

DLM-SVDD compares feature vectors $z$ and $z'$ with the radial basis function (RBF) kernel $k(z,z')=\exp(-\gamma\|z-z'\|_2^2)$, which equals $1$ for identical vectors and decays toward $0$ as they move apart, at a rate set by the bandwidth parameter $\gamma>0$. The kernel implicitly maps each vector $z$ to a point $\Phi(z)$ in a reproducing kernel Hilbert space (RKHS) $\mathcal H_k$, where inner products equal kernel values, $\langle\Phi(z),\Phi(z')\rangle_{\mathcal H_k}=k(z,z')$. This space can be infinite-dimensional and $\Phi$ is never computed, but distances in it follow exactly from kernel values. The kernel makes the boundary flexible, because a sphere in $\mathcal H_k$ corresponds to a curved region around the original feature vectors that can follow the shape of the normal data.

The training set contains $n$ inputs $x_j$ with labels $t_j$, where $t_j=+1$ for normal samples and $t_j=-1$ for  anomalies. We collect their indices in  $I_N=\{j: t_j=+1\}, I_A=\{j: t_j=-1\}$, and we use $i$ for an index in $I_N$, and $l$ for an index in $I_A$, while $j$ runs over all training samples. We write $z_j=\phi_\omega(x_j)$ for their features. DLM-SVDD describes normal data by a sphere in $\mathcal H_k$ with center $C$ and radius $r$. The center is a weighted combination of the mapped training features,
\[
C=\sum_{j=1}^{n}a_j\,\Phi(z_j),\qquad a_j=\alpha_j t_j,
\]
where $\alpha_j\ge0$ are weights found during training. Only the training features with nonzero weight, the support features, contribute to $C$, so the deployed detector stores only these. For a new input $x$ with feature vector $z=\phi_\omega(x)$, the anomaly score is its squared distance to the center. Expanding this distance with the kernel gives
\[
f(x)=\bigl\|\Phi(z)-C\bigr\|_{\mathcal H_k}^2
=1-2\sum_{j=1}^{n}a_j\,k(z,z_j)+\sum_{j,j'=1}^{n}a_ja_{j'}\,k(z_j,z_{j'}),
\]
where the leading $1$ comes from $k(z,z)=1$ and the last term equals $\|C\|_{\mathcal H_k}^2$, which does not depend on $x$. An input is declared normal when $f(x)\le r^2$ and anomalous otherwise.

Training uses the labeled anomalies to shape the sphere. DLM-SVDD also learns a margin $\rho$, and it encourages normal training samples to score below an inner boundary at squared distance $r^2-\rho^2$ and labeled anomalies to score above an outer boundary at squared distance $r^2+\rho^2$, so that the two groups are separated by a gap of $2\rho^2$ in the squared score $f$. Training alternates between two steps. With the encoder fixed, the sphere is fitted by solving a convex problem for the weights $\alpha_j$ with the Frank--Wolfe algorithm \cite{jaggi2013frankwolfe}. With the sphere fixed, the encoder is updated by gradient descent to reduce violations of the two boundaries \cite{saei2026dlmsvdd}. The full objective, including its penalty exponent $p$ and margin weight $\nu$, is given in Appendix~\ref{app:dlmsvdd}.

For certification, only the deployed detector matters, meaning the encoder, the support features $z_j$ with their weights $a_j$, the bandwidth $\gamma$, and the radius $r$. The certificate we derive holds for this deployed detector regardless of the training.

\section{Threat Model and Security Definitions}
\label{sec:threat}

This section sets out the threat model. We first describe the detector and the adversary, then state the security properties we want to guarantee, and finally define what a certifier is and when it can be trusted.

\subsection{Detector}
\label{subsec:threat-detector}

Inputs are vectors in an input domain $\mathcal X\subseteq\mathbb R^d$. For the images in our experiments, with pixel values in $[0,1]$, the domain is $\mathcal X=[0,1]^{d}$, where $d$ is the number of pixel values. A score-based detector assigns every input an anomaly score $s(x)$, where larger values mean more anomalous, and compares it with a fixed threshold $\lambda$. Its decision is
\[
\hat y(x)=
\begin{cases}
+1 \ (\text{normal}), & s(x)\le\lambda,\\
-1 \ (\text{anomalous}), & s(x)>\lambda .
\end{cases}
\]
Each test input also has a true label $y(x)\in\{+1,-1\}$, with the same convention, and the decision is correct when $\hat y(x)=y(x)$. The detector is fixed after training and it is also deterministic, meaning that the same input always receives the same score. Section~\ref{subsec:exp-baselines} evaluates a randomized detector.

 For DLM-SVDD, the score is the distance $s(x)=\sqrt{f(x)}$ and the threshold is the radius $\lambda=r$ (Section~\ref{subsec:bg-dlmsvdd}). Taking the square root of $f$ changes no decision, since $f(x)\le r^2$ exactly when $\sqrt{f(x)}\le r$. OCSDF and median-smoothed detectors also compare a real-valued score with a threshold, so they fit the same description.

Anomaly detectors are also judged by how well their scores rank anomalies above normal inputs (how well the scores separate the two groups), independently of any threshold. For a test set with $n_A$ anomalies and $n_N$ normal inputs, the AUROC is the fraction of pairs, each made of one anomaly $x_A$ and one normal input $x_N$, in which the anomaly is scored higher,
\[
\mathrm{AUROC}
=\frac{1}{n_A n_N}\sum_{A,N}\Bigl(
\mathbf 1\bigl[s(x_A)>s(x_N)\bigr]
+\tfrac12\,\mathbf 1\bigl[s(x_A)=s(x_N)\bigr]\Bigr),
\]
where $\mathbf 1[\cdot]$ equals $1$ when its condition holds and $0$ otherwise, and a tie counts as half a correct pair. This pairwise form equals the area under the empirical ROC curve.

\subsection{Adversary}
\label{subsec:threat-adversary}

For an input $x$ and a perturbation budget $\eps\ge0$, the set of admissible perturbations is
\[
\mathcal S_\eps(x)=\bigl\{\delta\in\mathbb R^{d}\ :\ \|\delta\|_2\le\eps,\ x+\delta\in\mathcal X\bigr\}.
\]
The $\ell_2$ norm is our default, and other norms are treated in Appendix~\ref{app:norms}. The adversary is limited only by the budget $\eps$. It knows the detector completely, including its architecture, trained parameters, threshold, and certification procedure, following Kerckhoffs's principle that a system should stay secure even when everything about it is public \cite{kerckhoffs1883cryptographie}. It has unlimited computation and may choose any admissible perturbation, so every concrete attack, such as PGD \cite{madry2018pgd}, FMN \cite{pintor2021fmn}, or AutoAttack \cite{croce2020autoattack}, is a weaker special case. It acts only at test time, changing each attacked input by its own admissible perturbation, and cannot modify the training data, the trained parameters, or the threshold. As is standard, we assume that a perturbation within the budget does not change the true label of an input. This lets us evaluate perturbed inputs with their original labels, as in the worst-case AUROC below, while the certificates themselves only bound how far the score can move. In security terms, this is a perfect-knowledge adversary acting at test time \cite{biggio2018wild}. Evasion attacks harm the integrity of the detector, and false-alarm attacks harm its availability.

\subsection{Security Properties}
\label{subsec:threat-games}

Following the game-based style of \cite{cullina2018pac, diochnos2018adversarial}, we state each security property as a game between a challenger and an adversary. Because the detector is deterministic and the adversary is unbounded, the adversary wins a game exactly when some admissible perturbation satisfies its winning condition, so a guarantee that the adversary cannot win is a statement about every admissible perturbation.

\begin{definition}[Attack games]
\label{def:games}
Both games proceed in three steps. First, the challenger fixes the trained detector, its threshold, and the budget $\eps$, and makes all of them public. Second, the inputs under attack are fixed. They can be any test inputs that arrive at deployment, so a guarantee holds for every input it is stated for. Third, the adversary answers with admissible perturbations and wins if the winning condition holds. In the decision-change game $\textsf{DEC}_\eps(x)$, the input is $x$, and the adversary wins if it returns $\delta\in\mathcal S_\eps(x)$ with $\hat y(x+\delta)\neq\hat y(x)$. In the ranking game $\textsf{RANK}_\eps(x_A,x_N)$, the inputs are an anomalous test input $x_A$ and a normal test input $x_N$, and the adversary wins if it returns $\delta_A\in\mathcal S_\eps(x_A)$ and $\delta_N\in\mathcal S_\eps(x_N)$ with $s(x_A+\delta_A)\le s(x_N+\delta_N)$.
\end{definition}

For a correctly flagged anomaly, winning $\textsf{DEC}_\eps(x)$ is an evasion attack, and for a correctly accepted normal input it is a false-alarm attack. A guarantee for $\textsf{DEC}_\eps(x)$ therefore covers both directions at once. When the whole test set is attacked, each input $x_j$ receives its own perturbation, all chosen together, and the lowest AUROC the adversary can reach is the worst-case AUROC,
\[
\mathrm{AUROC}^{\mathrm{wc}}_\eps
=\min_{\delta_j\in\mathcal S_\eps(x_j)\ \text{for all } j}\,
\mathrm{AUROC}\bigl(\{s(x_j+\delta_j)\}\bigr).
\]
The ranking game gives the adversary more freedom than this, since it may use a different perturbation of the same anomaly against each normal input. This is why certifying each pair separately is enough to bound the worst-case AUROC, as Proposition~\ref{prop:cauc} shows.

For a single input, the smallest perturbation that changes the decision defines the true robustness radius
\[
R_{\mathrm{true}}(x)=\inf\bigl\{\|\delta\|_2\ :\ x+\delta\in\mathcal X,\ \hat y(x+\delta)\neq\hat y(x)\bigr\},
\]
with $R_{\mathrm{true}}(x)=+\infty$ when no such perturbation exists. No adversary can win $\textsf{DEC}_\eps(x)$ when $\eps<R_{\mathrm{true}}(x)$, but $R_{\mathrm{true}}(x)$ is generally unknown, and computing it exactly is NP-hard already for ReLU networks \cite{katz2017reluplex}.

\subsection{Certifiers and Soundness}
\label{subsec:threat-certifiers}

A certifier replaces the unknown true radius $R_{\mathrm{true}}(x)$ with a certified radius $R_{\mathrm{cert}}(x)$ that can be computed and is guaranteed not to overstate it.

\begin{definition}[Certifiers]
\label{def:certifiers}
A decision certifier computes, without running any attack, a radius $R_{\mathrm{cert}}(x)$ that satisfies $R_{\mathrm{cert}}(x)\le R_{\mathrm{true}}(x)$ for every input. A score certifier computes, for every input and budget, an interval $[\ell(x,\eps),u(x,\eps)]$, where $\ell$ does not increase and $u$ does not decrease as $\eps$ grows, that contains every score the adversary can produce, meaning $\ell(x,\eps)\le s(x+\delta)\le u(x,\eps)$ for every $\delta\in\mathcal S_\eps(x)$. We call these requirements soundness, and a method that violates them for some input is not a certifier. The simplest score certifier is the interval $[s(x)-B(x,\eps),\,s(x)+B(x,\eps)]$, where $B(x,\eps)$ bounds $|s(x+\delta)-s(x)|$ over all admissible $\delta$.
\end{definition}

Attacks measure how conservative a certifier is. Any successful attack gives an upper bound on the true radius, and we write $R_{\mathrm{flip}}(x)$ for the smallest successful perturbation found by the attacks we run, so that
\[
R_{\mathrm{cert}}(x)\le R_{\mathrm{true}}(x)\le R_{\mathrm{flip}}(x).
\]

\begin{figure}[t]
\centering
\begin{tikzpicture}[x=1.5cm,y=1cm,>=Latex]
\coordinate (O)  at (0,0);
\coordinate (Rc) at (1.6,0);
\coordinate (Rt) at (3.1,0);
\coordinate (Rf) at (4.4,0);

\draw[->,thick] (0,0) -- (5.1,0);
\node[below] at (5.1,-0.05) {$\|\delta\|_2$};

\draw[line width=2.5pt,blue!70!black] (O) -- (Rc);
\draw[line width=2.5pt,orange!85!black,dashed] (Rc) -- (Rt);
\draw[line width=2.5pt,gray,dotted] (Rt) -- (Rf);

\foreach \p/\lab in {O/{$0$}, Rc/{$R_{\mathrm{cert}}$}, Rt/{$R_{\mathrm{true}}$}, Rf/{$R_{\mathrm{flip}}$}}{
  \draw[thick] (\p) ++(0,-0.08) -- ++(0,0.16);
  \node[below=3pt] at (\p) {\small \lab};
}

\node[align=center,blue!70!black] at (0.8,0.5) {\scriptsize certified};
\node[align=center,orange!85!black] at (2.35,0.55) {\scriptsize unchanged,\\[-2pt]\scriptsize not certified};
\node[align=center,gray!80!black] at (3.75,0.55) {\scriptsize missed by\\[-2pt]\scriptsize the attack};
\end{tikzpicture}
\caption{The figure shows the three important radii for one test input. No perturbation with $\|\delta\|_2<R_{\mathrm{cert}}$ changes the decision. Perturbations strictly between $R_{\mathrm{cert}}$ and $R_{\mathrm{true}}$ also leave it unchanged but are not certified, and the attack finds a decision change only at $R_{\mathrm{flip}}\ge R_{\mathrm{true}}$. The ratio $T_R=R_{\mathrm{cert}}/R_{\mathrm{flip}}$ is therefore a lower estimate of $R_{\mathrm{cert}}/R_{\mathrm{true}}$.}
\label{fig:radii}
\end{figure}
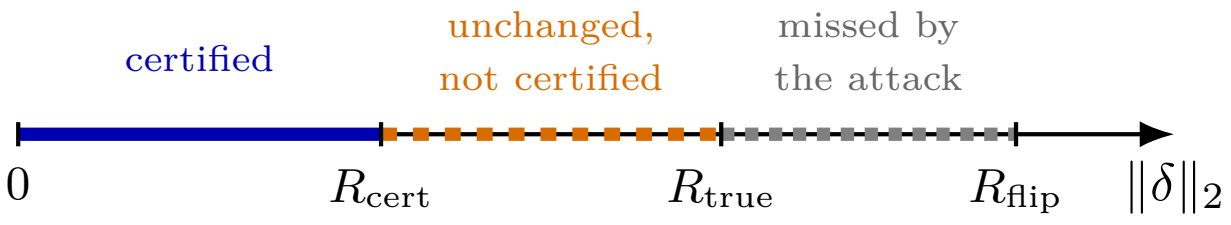

For inputs on which an attack succeeds, the ratio $T_R(x)=R_{\mathrm{cert}}(x)/R_{\mathrm{flip}}(x)$ is therefore a lower bound on the true tightness $R_{\mathrm{cert}}(x)/R_{\mathrm{true}}(x)$, since $R_{\mathrm{flip}}(x)\ge R_{\mathrm{true}}(x)$, and a stronger attack could only make it larger. Figure~\ref{fig:radii} illustrates the three radii. Tightness describes the certificate rather than the detector, since a detector that is easy to fool can still have a tight certificate with a small radius. We therefore compare detectors by certified AUROC, and we report the certified radius and its tightness to analyze where each certificate is strong or loses.

\subsection{From Score Intervals to Certified Guarantees}
\label{subsec:threat-derived}

The following two results turn any sound score certifier into guarantees for single decisions and for ranking.

\begin{proposition}[Certified decisions at every threshold]
\label{prop:threshold-uniform}
Let $[\ell,u]$ be a sound score certifier. For every threshold $\lambda'$ with $u(x,\eps)<\lambda'$ or $\ell(x,\eps)>\lambda'$, no admissible perturbation changes the decision at $\lambda'$. In particular,
\[
R_{\mathrm{cert}}(x)=\sup\bigl\{\eps\ge0\ :\ u(x,\eps)<\lambda\ \text{or}\ \ell(x,\eps)>\lambda\bigr\},
\]
($R_{\mathrm{cert}}(x)=0$ if the set is empty) is a sound decision certifier.
\end{proposition}

\begin{proof}
If $u(x,\eps)<\lambda'$, then $s(x+\delta)\le u(x,\eps)<\lambda'$ for every admissible $\delta$, so the input stays normal. If $\ell(x,\eps)>\lambda'$, then $s(x+\delta)\ge\ell(x,\eps)>\lambda'$, so it stays anomalous. For the radius, any $\eps<R_{\mathrm{cert}}(x)$ has some $\eps'>\eps$ in the set above, and because $\ell$ does not increase and $u$ does not decrease in $\eps$, the condition that holds at $\eps'$ also holds at $\eps$. The first part then applies with $\lambda'=\lambda$.
\end{proof}

In the terms of Definition~\ref{def:games}, no adversary can win $\textsf{DEC}_\eps(x)$ for any $\eps<R_{\mathrm{cert}}(x)$. The interval does not depend on the threshold, so if an operator later changes the threshold, the decision stays certified whenever the new threshold lies outside the interval, without recomputing it.

\begin{proposition}[Certified AUROC]
\label{prop:cauc}
Let $[\ell,u]$ be a sound score certifier, and define the certified AUROC as the fraction of certified pairs,
\[
\mathrm{cAUC}_\eps
=\frac{1}{n_A n_N}\sum_{A,N}\mathbf 1\bigl[\ell(x_A,\eps)>u(x_N,\eps)\bigr].
\]
Then $\mathrm{cAUC}_\eps\le\mathrm{AUROC}^{\mathrm{wc}}_\eps\le\mathrm{AUROC}$.
\end{proposition}

\begin{proof}
For a certified pair and any admissible $\delta_A,\delta_N$, we have $s(x_A+\delta_A)\ge\ell(x_A,\eps)>u(x_N,\eps)\ge s(x_N+\delta_N)$, so the adversary cannot win $\textsf{RANK}_\eps(x_A,x_N)$. Whatever perturbations the adversary chooses for the whole test set, every certified pair therefore contributes $1$ to the perturbed AUROC, and every other pair contributes at least $0$. This gives the first inequality, and the second holds by applying  no perturbations.
\end{proof}

For a detector whose score is $1$-Lipschitz, such as OCSDF, the interval of Definition~\ref{def:certifiers} is $[s(x)-\eps,\,s(x)+\eps]$ for every input, and $\mathrm{cAUC}_\eps$ then reduces to the certified AUROC introduced by OCSDF \cite{bethune2023ocsdf}. Our definition generalizes it by giving each input its own interval, which the per-input bounds of Section~\ref{sec:method} require.

\subsection{Scope of the Guarantees}
\label{subsec:threat-scope}

Our certificates are deterministic, meaning they hold for every admissible perturbation with no failure probability, unlike randomized smoothing. Any certifier is also only as sound as its own computation. For ours, the declared Lipschitz bound must hold and floating-point rounding must not change a decision near the threshold, and Sections~\ref{subsec:method-compute}, \ref{subsec:exp-setup}, and~\ref{subsec:exp-soundness} describe how we check both.

\section{Certifying DLM-SVDD}
\label{sec:method}

Section~\ref{sec:threat} reduced every guarantee we want to one object, a certified score interval $[\ell(x,\eps),u(x,\eps)]$ that contains every score an attacker can produce with a perturbation of size at most $\eps$. From it, Proposition~\ref{prop:threshold-uniform} gives the certified radius $R_{\mathrm{cert}}(x)$, the largest budget within which the decision cannot change, and Proposition~\ref{prop:cauc} gives the certified AUROC. Any interval that contains all reachable scores is sound, even a trivially wide one, so our goal is an interval that is as narrow as possible, which makes the certified radius as large as possible. The result, stated in Theorem~\ref{thm:main-result}, is that for any input a single forward pass yields such an interval, which provably contains every score an attacker can reach within the budget, with no failure probability and without running any attack.

\begin{figure*}[t]
\centering
\begin{tikzpicture}[>=Latex, font=\small]
\foreach \x/\t in {0/{Input space $\mathcal X$}, 4.6/{Feature space $\mathbb R^{d_z}$}, 9.2/{RKHS $\mathcal H_k$}, 13.8/{Score}}{
  \draw[rounded corners, gray!50] (\x,0) rectangle ++(3.4,2.6);
  \node[anchor=south] at (\x+1.7,2.6) {\t};
}

\fill (1.5,1.3) circle (1.5pt) node[below left] {$x$};
\draw[dashed] (1.5,1.3) circle (0.6);
\draw[->] (1.5,1.3) -- ++(0.6,0) node[midway, above] {\scriptsize $\eps$};

\draw[gray] (6.3,1.3) circle (1.1);
\node[gray] at (6.3,0.25) [above] {\scriptsize unit ball};
\fill (6.55,1.45) circle (1.5pt) node[below left] {$z$};
\draw[dashed] (6.55,1.45) circle (0.45);
\draw[->] (6.55,1.45) -- ++(0.45,0) node[midway, above] {\scriptsize $\Delta$};

\draw[thick] (11.6,0.7) arc (0:90:1.6);
\node at (11.95,2.05) {\scriptsize $r$};
\fill (10.0,0.7) circle (1.5pt) node[below left] {$C$};
\draw[gray!60] (10.0,0.7) -- (10.78,1.48);
\fill (10.78,1.48) circle (1.5pt) node[above left] {\scriptsize $\Phi(z)$};
\draw[dashed] (10.78,1.48) circle (0.35);
\node[right] at (11.1,1.35) {\scriptsize $B$};

\draw[->] (14.0,1.0) -- (17.0,1.0);
\fill (15.0,1.0) circle (1.5pt) node[below] {\scriptsize $s(x)$};
\draw[thick] (16.2,0.9) -- (16.2,1.1) node[above] {\scriptsize $r$};
\draw[|-|, thick, blue!70!black] (14.6,1.45) -- (15.4,1.45) node[midway, above] {\scriptsize $s(x)\pm B$};
\draw[<->] (15.0,0.45) -- (16.2,0.45) node[midway, below] {\scriptsize $m(x)$};

\draw[->, thick] (3.45,1.3) -- (4.55,1.3) node[midway, above, align=center] {\scriptsize $\phi_\omega$\\[-2pt]\scriptsize Prop.~\ref{prop:dw}};
\draw[->, thick] (8.05,1.3) -- (9.15,1.3) node[midway, above, align=center] {\scriptsize $\Phi$, exact\\[-2pt]\scriptsize Lem.~\ref{lem:rbf-metric}};
\draw[->, thick] (12.65,1.3) -- (13.75,1.3) node[midway, above, align=center] {\scriptsize distance\\[-2pt]\scriptsize Lem.~\ref{lem:reverse-triangle}};

\draw[->, thick, black] (15.6,-0.3) -- (1.5,-0.3) node[midway, below] {\scriptsize certificate, read backward: margin $m(x)$ $\to$ feature distance $h_\gamma^{-1}(m(x))$ $\to$ input radius $R_{\mathrm{cert}}(x)=h_\gamma^{-1}(m(x))/L_\phi$};
\end{tikzpicture}
\caption{This figure depicts the path of a perturbation through certified DLM-SVDD, which is crucial for our method of certification. Read forward (top arrows), a perturbation of size $\eps$ moves the feature vector by at most $\Delta=L_\phi(x,\eps)\,\eps$, the RBF map turns this exactly into a movement of at most $B=h_\gamma(\Delta)$ in the RKHS, and the score moves by at most $B$. Read backward (bottom arrow), the margin $m(x)$ is converted into a feature distance and then into the certified input radius, shown here for the finite-radius case with a constant encoder bound $L_\phi$.}
\label{fig:pipeline}
\end{figure*}
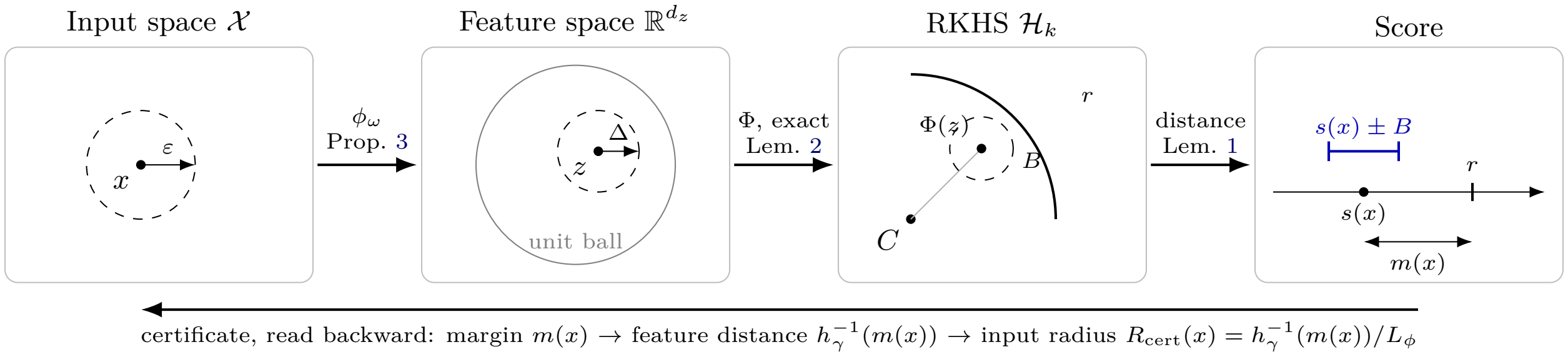

We obtain such an interval by following a perturbation through the detector in two directions, as shown in Figure~\ref{fig:pipeline}. In the forward direction, we bound how far each step can move. A perturbation of size $\eps$ moves the feature vector $z$ by at most $L_\phi\eps$, where $L_\phi$ is the Lipschitz constant of the encoder, the largest factor by which it can stretch a change in its input. The RBF kernel turns this into an exact movement of the image $\Phi(z)$ in the RKHS, and the geometry of the sphere turns that into a bound on the change in the distance from $\Phi(z)$ to the center $C$, which is the score. In the backward direction, we start from the margin $m(x)$, the distance of the input from the decision boundary, and invert the same steps to find the largest input perturbation that cannot cross it, which is the certified radius. Only the encoder step depends on the network, so the smaller $L_\phi$, the larger the certificate.

To reach this goal, the section proceeds in four steps. First, it expresses the decision as a distance to the decision sphere, the margin $m(x)$ (Section~\ref{subsec:method-signed-distance}). Second, it bounds the kernel steps exactly and obtains a basic interval for any given Lipschitz constant of the encoder (Sections~\ref{subsec:method-rkhs} and~\ref{subsec:method-theorem}). Third, it computes that constant, first for all inputs and then more tightly for each input (Section~\ref{subsec:method-encoder}). Fourth, it narrows the interval with two further properties of the RBF kernel (Section~\ref{subsec:method-routes}). Section~\ref{subsec:method-main} combines these steps into the main guarantee, the last two subsections explain how to compute the certificate and how to train the encoder to enlarge it, and Table~\ref{tab:notation} in Appendix~\ref{app:notation} summarizes the notation.

\subsection{Signed Distance to the Learned Sphere}
\label{subsec:method-signed-distance}

The score $s(x)=\sqrt{f(x)}$ is the distance in $\mathcal H_k$ between the mapped feature vector $\Phi(\phi_\omega(x))$ and the center $C$, and the decision boundary is the sphere of radius $r$ around $C$. We define $g(x)=r-s(x)$. The decision is normal exactly when $g(x)\ge0$ and anomalous exactly when $g(x)<0$, and $g(x)=0$ exactly on the sphere, where the tie counts as normal as in Section~\ref{subsec:threat-detector}. The magnitude of $g$ has a direct geometric meaning. For any point $u\in\mathcal H_k$, the closest point of the sphere lies on the ray from $C$ through $u$, so the distance from $u$ to the sphere is $\bigl|\|u-C\|_{\mathcal H_k}-r\bigr|$. Applied to $u=\Phi(\phi_\omega(x))$, this shows that $m(x)=|g(x)|=|s(x)-r|$ is the distance from the mapped input to the decision sphere, and $g$ is the signed distance to that sphere. We call $m(x)$ the margin of $x$. Unlike the training margin $\rho$ of Section~\ref{subsec:bg-dlmsvdd}, which is a single value fixed during training, $m(x)$ is measured  at deployment.

This signed distance is measured to the sphere that DLM-SVDD has learned in $\mathcal H_k$, and it is read directly from the trained detector. Its value is that it makes the decision geometric. An input can change its decision only if its mapped feature vector crosses the sphere, so any decision-changing perturbation must move $\Phi(\phi_\omega(x))$ by at least $m(x)$ in $\mathcal H_k$.

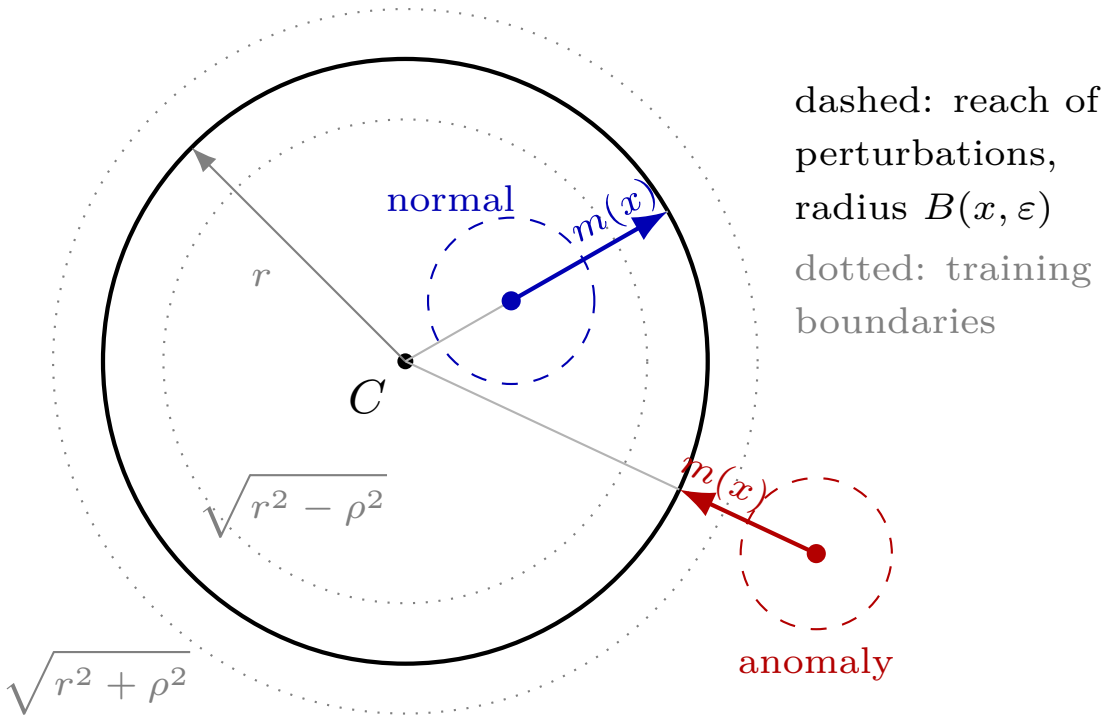
\begin{figure}[t]
\centering
\begin{tikzpicture}[scale=1.0,>=Latex]
\draw[gray,thin,dotted] (0,0) circle (1.6);
\draw[gray,thin,dotted] (0,0) circle (2.33);
\node[gray] at (-0.75,-0.95) {\scriptsize $\sqrt{r^2-\rho^2}$};
\node[gray] at (-2.05,-2.12) {\scriptsize $\sqrt{r^2+\rho^2}$};

\draw[thick] (0,0) circle (2);
\fill (0,0) circle (1.5pt) node[below left] {\small $C$};
\draw[->,gray] (0,0) -- (-1.414,1.414);
\node[gray] at (-0.95,0.55) {\scriptsize $r$};

\coordinate (N) at (0.70,0.40);
\coordinate (NB) at (1.736,0.992);
\draw[gray!60,thin] (0,0) -- (NB);
\draw[dashed,blue!70!black] (N) circle (0.55);
\draw[->,blue!70!black,thick] (N) -- (NB)
  node[pos=0.74, above, sloped, inner sep=1pt] {\scriptsize $m(x)$};
\fill[blue!70!black] (N) circle (1.8pt);
\node[blue!70!black] at (0.30,1.08) {\scriptsize normal};

\coordinate (A) at (2.718,-1.272);
\coordinate (AB) at (1.812,-0.848);
\draw[gray!60,thin] (0,0) -- (AB);
\draw[dashed,red!70!black] (A) circle (0.5);
\draw[->,red!70!black,thick] (A) -- (AB)
  node[pos=0.75, above, sloped, inner sep=1pt] {\scriptsize $m(x)$};
\fill[red!70!black] (A) circle (1.8pt);
\node[red!70!black] at (2.718,-2.0) {\scriptsize anomaly};

\node[align=left,anchor=west] at (2.45,1.35) {\scriptsize dashed: reach of\\[-2pt]\scriptsize perturbations,\\[-2pt]\scriptsize radius $B(x,\eps)$};
\node[align=left,anchor=west,gray] at (2.45,0.45) {\scriptsize dotted: training\\[-2pt]\scriptsize boundaries};
\end{tikzpicture}
\caption{Geometry of the certificate in the RKHS. The decision cannot change while the dashed circle of radius $B(x,\eps)$ stays within the margin $m(x)$ (arrows). The dotted training boundaries are not used by the certificate.}
\label{fig:geometry}
\end{figure}

The rest of this section bounds how far a perturbation of size $\eps$ can move it, and Figure~\ref{fig:geometry} illustrates the resulting certificate.

\subsection{From Features to the RKHS}
\label{subsec:method-rkhs}

We first show that the score cannot move more than the mapped feature vector does. It is convenient to write the score as a function of the feature vector, $s_{\mathcal H}(z)=\|\Phi(z)-C\|_{\mathcal H_k}$, so that $s(x)=s_{\mathcal H}(\phi_\omega(x))$.

\begin{lemma}[The score moves no more than its RKHS image]
\label{lem:reverse-triangle}
For any two feature vectors $z,z'\in\mathbb R^{d_z}$, we have $|s_{\mathcal H}(z)-s_{\mathcal H}(z')|\le\|\Phi(z)-\Phi(z')\|_{\mathcal H_k}$.
\end{lemma}

\begin{proof}
In any Hilbert space, the reverse triangle inequality gives $\bigl|\|u-C\|-\|v-C\|\bigr|\le\|u-v\|$ for all points $u$ and $v$. Taking $u=\Phi(z)$ and $v=\Phi(z')$ gives the result.
\end{proof}

The next step measures how far the RKHS image moves when the feature vector moves. For the RBF kernel, this distance has an exact closed form.

\begin{lemma}[Exact RBF metric]
\label{lem:rbf-metric}
For the RBF kernel and any two feature vectors $z,z'\in\mathbb R^{d_z}$,
\[
\bigl\|\Phi(z)-\Phi(z')\bigr\|_{\mathcal H_k}=h_\gamma\bigl(\|z-z'\|_2\bigr),
\]
where $h_\gamma(t)=\sqrt{2(1-e^{-\gamma t^2})}$.
\end{lemma}

\begin{proof}
Expanding the squared norm with the kernel gives $\|\Phi(z)-\Phi(z')\|_{\mathcal H_k}^2=k(z,z)+k(z',z')-2k(z,z')$. Since $k(z,z)=k(z',z')=1$ and $k(z,z')=e^{-\gamma\|z-z'\|_2^2}$, this equals $2\bigl(1-e^{-\gamma\|z-z'\|_2^2}\bigr)$.
\end{proof}

The function $h_\gamma$ is increasing, starts at $h_\gamma(0)=0$, and never exceeds $\sqrt2$. Lemma~\ref{lem:rbf-metric} is an identity rather than a bound, so this step loses nothing. When the feature vector moves by a distance $t$, its RKHS image moves by exactly $h_\gamma(t)$. Bounds through an RBF kernel have also been used for kernel classifiers \cite{hein2017lipschitz} and Gaussian processes \cite{cardelli2019gp}.

\subsection{Certified Score Intervals}
\label{subsec:method-theorem}

The remaining step, from the input to its feature vector, depends on the encoder. We state what the certificate needs from it as an assumption on its Lipschitz constant, and in Section~\ref{subsec:method-encoder} we show that a Lipschitz-constrained encoder with a safe final normalization satisfies it, with a constant that can be computed separately for each input.

\begin{assumption}[Lipschitz constant of the encoder]
\label{ass:encoder}
For every input $x$ and budget $\eps$, there is a constant $L_\phi(x,\eps)$ such that
\[
\bigl\|\phi_\omega(x+\delta)-\phi_\omega(x)\bigr\|_2\le L_\phi(x,\eps)\,\|\delta\|_2
\quad\text{for every }\delta\in\mathcal S_\eps(x),
\]
and the product $L_\phi(x,\eps)\,\eps$ does not decrease as $\eps$ grows. Also, every feature vector lies in the unit ball, $\|\phi_\omega(x)\|_2\le1$.
\end{assumption}

The unit-ball condition means that any two feature vectors are at distance at most $2$ from each other, which caps how far a perturbation can move a feature vector regardless of its size. Combining the three steps gives an explicit form of the score bound $B(x,\eps)$ of Definition~\ref{def:certifiers}, an upper bound on the largest change in score that an allowed perturbation   can cause.

\begin{theorem}[Certified score interval for DLM-SVDD]
\label{thm:main}
Under Assumption~\ref{ass:encoder}, and with the score computed using the exact RBF kernel, define the score bound
\[
B(x,\eps)=h_\gamma\bigl(\min\{L_\phi(x,\eps)\,\eps,\ 2\}\bigr).
\]
Then $|s(x+\delta)-s(x)|\le B(x,\eps)$ for every $\delta\in\mathcal S_\eps(x)$, and  $[s(x)-B(x,\eps),\,s(x)+B(x,\eps)]$ is a sound score certifier.
\end{theorem}

\begin{proof}
Let $z=\phi_\omega(x)$ and $z'=\phi_\omega(x+\delta)$. By Lemmas~\ref{lem:reverse-triangle} and~\ref{lem:rbf-metric}, $|s(x+\delta)-s(x)|\le\|\Phi(z')-\Phi(z)\|_{\mathcal H_k}=h_\gamma(\|z'-z\|_2)$. Assumption~\ref{ass:encoder} gives $\|z'-z\|_2\le L_\phi(x,\eps)\|\delta\|_2\le L_\phi(x,\eps)\,\eps$, and the unit-ball condition gives $\|z'-z\|_2\le2$. Since $h_\gamma$ is increasing, $h_\gamma(\|z'-z\|_2)\le B(x,\eps)$. Finally, $B$ does not decrease in $\eps$, because $L_\phi(x,\eps)\,\eps$ does not decrease and $h_\gamma$ is increasing, so the interval satisfies Definition~\ref{def:certifiers}.
\end{proof}

By Propositions~\ref{prop:threshold-uniform} and~\ref{prop:cauc}, Theorem~\ref{thm:main} immediately gives certified decisions at every threshold outside the interval and a certified AUROC. For the decision at the deployed threshold, the interval condition of Proposition~\ref{prop:threshold-uniform} reduces to $B(x,\eps)<m(x)$, which gives a closed-form radius when the encoder bound does not depend on $\eps$.

\begin{corollary}[Certified radius]
\label{cor:radius}
If $L_\phi(x,\eps)=L_\phi$ for all $\eps$, the certified radius of Proposition~\ref{prop:threshold-uniform} is
\[
R_{\mathrm{cert}}(x)=
\begin{cases}
0, & m(x)=0,\\[0.5ex]
h_\gamma^{-1}\bigl(m(x)\bigr)/L_\phi, & 0<m(x)\le h_\gamma(2),\\[0.5ex]
+\infty, & m(x)>h_\gamma(2),
\end{cases}
\]
where $h_\gamma^{-1}(m)=\sqrt{-\log(1-m^2/2)/\gamma}$ is the inverse of $h_\gamma$. When $L_\phi(x,\eps)$ depends on $\eps$, the radius is found by a one-dimensional search over $\eps$, which is valid because $B(x,\eps)$ does not decrease in $\eps$.
\end{corollary}

\begin{proof}
For $0<m(x)\le h_\gamma(2)$, the condition $B(x,\eps)<m(x)$ holds exactly when $L_\phi\,\eps<h_\gamma^{-1}(m(x))$, and $h_\gamma^{-1}(m(x))\le2$. The supremum of such $\eps$ is the stated value. For $m(x)>h_\gamma(2)$, the condition holds for every $\eps$, since $B(x,\eps)\le h_\gamma(2)$. For $m(x)=0$, no $\eps$ satisfies it.
\end{proof}

An infinite radius arises only for a degenerate detector whose decision is constant. All results in this section assume the exact RBF kernel. Approximations such as random features do not preserve $k(z,z)=1$ or Lemma~\ref{lem:rbf-metric}, so the certificate does not apply to them without a separate bound on the approximation error.

\subsection{Bounding the Lipschitz Constant of the Encoder}
\label{subsec:method-encoder}

We now show how to compute a Lipschitz constant $L_\phi(x,\eps)$ for the encoder that satisfies Assumption~\ref{ass:encoder}. We write the encoder as $\phi_\omega=N\circ v$, where $v$ is the network before its last layer and $N$ is a final normalization that places every feature vector in the unit ball. The two parts are bounded separately.

For the network $v$, suppose it is a composition of layers $v=v_M\circ\cdots\circ v_1$, and each layer has a certified Lipschitz constant $L_m$, a bound on how much it can stretch its input, meaning $\|v_m(a)-v_m(b)\|_2\le L_m\|a-b\|_2$ for all $a,b$. Therefore,
\[
\|v(x+\delta)-v(x)\|_2\le L_{\mathrm{pre}}\|\delta\|_2,
\qquad
L_{\mathrm{pre}}=\prod_{m=1}^{M}L_m
\]
can be obtained by chaining these bounds.
This product is a sound (but maybe not tight) upper bound. It is small only if every layer has a small bound, which is why certification needs layers that are Lipschitz by construction. Section~\ref{sec:experiments} describes the layers we use, all of which have $L_m\le1$.

The final normalization is the safe normalization $N(a)=a/\max(\|a\|_2,\tau_{\mathrm{sn}})$ with a floor $\tau_{\mathrm{sn}}>0$. It divides a vector by its length when that length is at least $\tau_{\mathrm{sn}}$, and by $\tau_{\mathrm{sn}}$ otherwise. So, a vector shorter than the floor is only rescaled, and a longer one is placed on the unit sphere. The floor is a hyperparameter (Section~\ref{subsec:exp-setup}).

\begin{lemma}[Safe normalization]
\label{lem:safe-norm}
For every $a$, $\|N(a)\|_2\le1$, and $\|N(a)-N(b)\|_2\le\|a-b\|_2/\tau_{\mathrm{sn}}$ for all $a,b$.
\end{lemma}

\begin{proof}
Let $P$ be the projection onto the ball of radius $\tau_{\mathrm{sn}}$, which leaves vectors inside the ball unchanged and scales vectors outside it to length $\tau_{\mathrm{sn}}$. Then $N(a)=P(a)/\tau_{\mathrm{sn}}$, so $\|N(a)\|_2\le1$. A projection onto a convex set never increases distances, so $\|P(a)-P(b)\|_2\le\|a-b\|_2$, and dividing by $\tau_{\mathrm{sn}}$ gives the second claim.
\end{proof}

Combining the two bounds, the constant $L_\phi=L_{\mathrm{pre}}/\tau_{\mathrm{sn}}$ satisfies Assumption~\ref{ass:encoder} for every input and budget. We call this constant the global
bound. For a vector shorter than the floor, the factor $1 / \tau_{\mathrm{sn}}$ is exact, because $N$ divides it by $\tau_{\mathrm{sn}}$. For a longer vector it is
loose, because $N$ divides it by its own length. The next result uses the actual length of each input's pre-normalization vector instead, and we call the constant it gives the per-input bound.

\begin{proposition}[Per-input encoder bound]
\label{prop:dw}
For an input $x$, let $R(x)=\|v(x)\|_2$ be the length of its pre-normalization vector. If $R(x)-L_{\mathrm{pre}}\eps>\tau_{\mathrm{sn}}$,  Assumption~\ref{ass:encoder} holds at $x$ and $\eps$ with
\[
L_\phi(x,\eps)=\frac{2L_{\mathrm{pre}}}{2R(x)-L_{\mathrm{pre}}\eps},
\]
which is smaller than the global constant $L_{\mathrm{pre}}/\tau_{\mathrm{sn}}$. Otherwise it holds with $L_\phi(x,\eps)=L_{\mathrm{pre}}/\tau_{\mathrm{sn}}$. In both cases, $L_\phi(x,\eps)\,\eps$ does not decrease as $\eps$ grows.
\end{proposition}

The proof, given in Appendix~\ref{app:proofs}, uses the Dunkl--Williams inequality \cite{dunkl1964norm} to bound how far two normalized vectors can be apart in terms of their lengths. Local Lipschitz bounds have also been derived for activation layers \cite{huang2021local}. The per-input bound replaces the factor $1/\tau_{\mathrm{sn}}$ with a factor close to $1/R(x)$. So, it matters most when the floor is far below the typical length $R(x)$, and it changes nothing for an input below the floor. Section~\ref{subsec:exp-steps} measures both cases. The refinement applies only while $\eps<(R(x)-\tau_{\mathrm{sn}})/L_{\mathrm{pre}}$, and for larger budgets the global bound takes over.

\subsection{Tighter Intervals from the RBF Geometry}
\label{subsec:method-routes}

Theorem~\ref{thm:main} uses only the fact that a perturbation moves the feature vector by at most
\[
\Delta(x,\eps)=\min\{L_\phi(x,\eps)\,\eps,\ 2\}.
\]
Two further properties of the RBF kernel give tighter intervals from the same displacement. Both bound the squared score $f$, and taking square roots turns them into intervals for $s=\sqrt f$.

The first property is that every mapped feature vector has unit length, since $\|\Phi(z)\|_{\mathcal H_k}^2=k(z,z)=1$. All mapped features therefore lie on the unit sphere of $\mathcal H_k$, and the score depends only on the angle $\theta(z)$ between $\Phi(z)$ and the center. With $c=\|C\|_{\mathcal H_k}$, the law of cosines gives $f(x)=F(\theta(\phi_\omega(x)))$ with
\[
F(\theta)=1+c^2-2c\cos\theta,
\]
which increases on $[0,\pi]$ when $c>0$. Two unit vectors at distance $h$ are at angle $\arccos(1-h^2/2)$, so by Lemma~\ref{lem:rbf-metric} a feature displacement of at most $\Delta$ moves $\Phi(z)$ along the sphere by an angle of at most $\alpha(\Delta)=\arccos(e^{-\gamma\Delta^2})$.

\begin{proposition}[Spherical-cap interval]
\label{prop:cap}
Let $c>0$, $\theta=\theta(\phi_\omega(x))$, and $\alpha=\alpha(\Delta(x,\eps))$. For every $\delta\in\mathcal S_\eps(x)$,
\[
F\bigl(\max\{\theta-\alpha,0\}\bigr)\le f(x+\delta)\le F\bigl(\min\{\theta+\alpha,\pi\}\bigr),
\]
and, after taking square roots, the resulting score interval is contained in the interval of Theorem~\ref{thm:main}.
\end{proposition}

If $c=0$, then $f(x)=1$ for every input, so the decision is constant and needs no certificate.

The second property is that the score is a smooth function of the feature vector, whose gradient is controlled by the kernel values at the support features. Let $g_\gamma(t)=2\gamma t\,e^{-\gamma t^2}$, which increases up to $t=1/\sqrt{2\gamma}$ and decreases after it, and let $d_j=\|\phi_\omega(x)-z_j\|_2$ be the distance to the $j$-th support feature. We define
\[
L_{\mathrm{loc}}(x,\Delta)=2\sum_{j=1}^{n}|a_j|\sup_{t\in I_j(\Delta)}g_\gamma(t),
\]
where $I_j(\Delta)=[\max\{d_j-\Delta,0\},\,\min\{d_j+\Delta,2\}]$.

\begin{proposition}[Local-gradient interval]
\label{prop:grad}
For every $\delta\in\mathcal S_\eps(x)$,
\[
|f(x+\delta)-f(x)|\le L_{\mathrm{loc}}\bigl(x,\Delta(x,\eps)\bigr)\,\Delta(x,\eps),
\]
and $L_{\mathrm{loc}}(x,\Delta)$ does not decrease as $\Delta$ grows.
\end{proposition}

Since $f\ge0$, this gives the interval $[\max\{0,f(x)-D\},\,f(x)+D]$ for $f(x+\delta)$, with $D=L_{\mathrm{loc}}(x,\Delta(x,\eps))\,\Delta(x,\eps)$, and its square root is a score interval. Unlike the other two intervals, this one uses where the feature vector lies relative to the support features, so it can be tighter when the kernel changes slowly around $z$. The final certified interval is the intersection of the three intervals, which is sound because each of them is (Theorem~\ref{thm:main-result}). For the decision at the deployed threshold, the intersection certifies an input exactly when at least one of the three intervals does. The proofs of Propositions~\ref{prop:cap} and~\ref{prop:grad} are given in Appendix~\ref{app:proofs}.

\subsection{Main Theoretical Result}
\label{subsec:method-main}

We now collect the results of this section into one guarantee, which holds for every admissible perturbation and does not weaken as stronger attacks are developed.

\begin{theorem}[Deterministic certification of DLM-SVDD]
\label{thm:main-result}
Let the encoder of DLM-SVDD be $\phi_\omega=N\circ v$, where $v$ is a composition of layers with certified bounds $L_1,\dots,L_M$ and $N$ is the safe normalization, and let the score be computed with the exact RBF kernel. For every input $x$ and budget $\eps$, let $[\ell(x,\eps),u(x,\eps)]$ be the intersection of the interval of Theorem~\ref{thm:main}, with $L_\phi(x,\eps)$ from Proposition~\ref{prop:dw}, and the square roots of the intervals of Propositions~\ref{prop:cap} (for $c>0$) and~\ref{prop:grad}. Then $[\ell,u]$ is a sound score certifier, and it is computed from a single forward pass of $x$. Consequently,
\begin{enumerate}
\item no adversary can win $\textsf{DEC}_\eps(x)$ for any $\eps<R_{\mathrm{cert}}(x)$, so no perturbation within the budget changes the decision in either the evasion or the false-alarm direction, and the same interval certifies the decision at every other threshold that lies outside it, and
\item no adversary can win $\textsf{RANK}_\eps(x_A,x_N)$ for any certified pair, so for every test set and budget $\eps$, the certified AUROC is a lower bound on the worst-case AUROC.
\end{enumerate}
\end{theorem}

\begin{proof}
By Lemma~\ref{lem:safe-norm} and Proposition~\ref{prop:dw}, the encoder satisfies Assumption~\ref{ass:encoder}, so the interval of Theorem~\ref{thm:main} is sound. The other two intervals are sound by Propositions~\ref{prop:cap} and~\ref{prop:grad}, and taking square roots preserves soundness because $s=\sqrt f$ is increasing. Each sound interval contains every score the adversary can produce, so their intersection does too. The intersection is never empty, since it contains $s(x)$, and its lower end does not increase and its upper end does not decrease in $\eps$, because this holds for each interval. The intersection is therefore a sound score certifier, and the two claims follow from Propositions~\ref{prop:threshold-uniform} and~\ref{prop:cauc}.
\end{proof}

\subsection{Computing the Certificate}
\label{subsec:method-compute}

The certificate needs only quantities available after one forward pass of $x$. The pass gives the pre-normalization vector $v(x)$ and its length $R(x)$, the feature vector $z=N(v(x))$, and the distances $d_j$ to the stored support features, from which the kernel values, the score $f(x)$, and the angle $\theta$ follow. The constants $L_{\mathrm{pre}}$, $\tau_{\mathrm{sn}}$, $\gamma$, $r$, and $c=\|C\|_{\mathcal H_k}$ (Table~\ref{tab:notation}) are fixed after training, and $c$ is recomputed exactly from the stored support features and weights, since the spherical-cap interval relies on it. At any budget, the three intervals follow in closed form, and the supremum in $L_{\mathrm{loc}}$ is obtained for each support feature from the shape of $g_\gamma$. The certified radius is found by bisection over $\eps$, which is valid because the certification condition of Proposition~\ref{prop:threshold-uniform} can only switch from true to false as $\eps$ grows. The certified AUROC at a budget is computed from the intervals of all test inputs by counting the pairs with $\ell(x_A,\eps)>u(x_N,\eps)$, which takes one sort of the interval ends. All certificate computations are carried out in double precision on the features produced by the forward pass, and the implementation checks that the three intervals overlap, as they must when the computation is exact. Rounding inside the forward pass itself is not covered by this check. Algorithm~\ref{alg:certify} in Appendix~\ref{app:algorithm} summarizes the procedure.

\subsection{Training for Certified Ranking}
\label{subsec:method-training}

The certificate holds for any trained detector, but training can make it larger. Since Section~\ref{subsec:threat-derived} measures certified ranking by the fraction of anomaly--normal pairs whose certified intervals stay separated, we train the encoder to keep pairs separated at large budgets. For an anomaly $x_A$ and a normal input $x_N$, let $d_{\mathrm{AN}}=s(x_A)-s(x_N)$ be their score gap and $B(x,\eps)$ the score bound of Theorem~\ref{thm:main} with the encoder bound of Proposition~\ref{prop:dw}. The pair is certified at budget $\eps$ when $d_{\mathrm{AN}}>B(x_A,\eps)+B(x_N,\eps)$. Replacing this test with a sigmoid and summing it over a grid of budgets $\eps_1,\dots,\eps_K$ up to $\eps_{\max}$ gives a smooth estimate of the largest budget at which the pair stays certified,
\[
\hat R_{\mathrm{AN}}=\frac{\eps_{\max}}{K}\sum_{k=1}^{K}\sigma\!\left(\frac{d_{\mathrm{AN}}-B(x_A,\eps_k)-B(x_N,\eps_k)}{T}\right).
\]
The certified-area loss is $\mathcal L_{\mathrm{area}}=1-\mathrm{mean}_{A,N}\,\hat R_{\mathrm{AN}}/\eps_{\max}$, which is a smooth version of one minus the area under the cAUC curve, and the encoder is trained on the clean margin loss of Appendix~\ref{app:dlmsvdd} plus $0.5\,\mathcal L_{\mathrm{area}}$. The grid, temperature, and schedule are given in Appendix~\ref{app:setup}.

\section{Experiments}
\label{sec:experiments}

Our experiments evaluate the soundness and tightness of the certificates (Section~\ref{subsec:exp-soundness}), the choice of certifiable encoder (Section~\ref{subsec:exp-backbones}), the contribution of each certificate step (Section~\ref{subsec:exp-steps}), the effect of training the encoder with our certification-aware loss (Section~\ref{subsec:exp-loss}), and the comparison with OCSDF and median smoothing (Section~\ref{subsec:exp-baselines}), after describing the setup in Section~\ref{subsec:exp-setup}.

\subsection{Setup}
\label{subsec:exp-setup}

\paragraph{Datasets and protocol}
We use Fashion-MNIST, CIFAR-10, and all $100$ fine classes of CIFAR-100 in the standard one-class protocol, where each class in turn is normal and all other classes are anomalies. Training uses the normal images of the chosen class and a pool of labeled anomalies, drawn uniformly from the other classes and $10\%$ the size of the normal set, so the labeled anomalies come from the same classes as the test anomalies, as in the usual semi-supervised setting \cite{ruff2020deepsad, arashloo2024lpsvdd}. Each configuration is trained with seeds $\{0,1,2\}$, which gives $30$ runs per configuration on Fashion-MNIST and CIFAR-10 and $300$ on CIFAR-100.

\paragraph{Detector and encoders}
Our DLM-SVDD models use the penalty exponent $p=2$ and the margin weight $\nu=10$ (Appendix~\ref{app:dlmsvdd}), and the RBF bandwidth $\gamma=0.25/\mu$, where $\mu$ is the median of $\|z_i-z_j\|_2^2$ over pairs of training features at the first boundary fit, kept fixed afterwards. We chose $p$ and $\nu$ by a screening study over $p\in\{1.1,2,5\}$ and $\nu\in\{2,2.5,3,4,5,7.5,10,15\}$. With $p=1.1$, most runs on the difficult CIFAR-10 classes ended with a zero radius, $p=5$ gave a lower certified AUROC, and $\nu=10$ is the smallest tested value that gives a valid positive-radius boundary in all $60$ screening runs while staying on the plateau of certified performance. This screening and every other selection, including the bandwidth rule, the checkpoints, the floor of the normalization, and the noise level of the smoothing baseline, use a held-out validation split of the training data, and the test set is used only for the final evaluation. The encoder is trained with the clean margin loss plus the certified-area loss of Section~\ref{subsec:method-training}. All encoders share one architecture, with six convolutional layers, MaxMin activations \cite{anil2019groupsort}, and the safe normalization with the floor $\tau_{\mathrm{sn}}=4$, selected on validation data from $\{0.05,0.5,1,2,4,8\}$ (Appendix~\ref{app:setup}), and they differ only in how the convolutions are built, namely SOC \cite{singla2021soc}, LOT \cite{xu2022lot}, Cayley \cite{trockman2021cayley}, BRO \cite{lai2025bro}, and AOL \cite{prach2022aol}. AOL is $1$-Lipschitz without being orthogonal and serves as a control. Appendix~\ref{app:setup} gives the architecture, the training procedure, and how we verify each layer's bound.

\paragraph{Attacks}
To bound the true radius $R_{\mathrm{true}}(x)$ from above, we search for the smallest decision-changing perturbation, whose norm gives $R_{\mathrm{flip}}(x)$, with two attacks, on $50$ normal and $50$ anomalous test inputs per model. The first is a variable-radius PGD attack \cite{madry2018pgd}, which also attacks each input at $0.98R_{\mathrm{cert}}(x)$ as a direct soundness test, and the second is the FMN minimum-norm attack \cite{pintor2021fmn}. All perturbed inputs stay in the $[0,1]$ image domain with an $\ell_2$ norm of at most $2$, and $R_{\mathrm{flip}}(x)$ is the smaller successful radius. Appendix~\ref{app:setup} gives the attack settings.

\paragraph{Metrics}
We report the clean AUROC and the certified AUROC at the $\ell_2$ budgets $\eps\in\{8,16,36,72\}/255$ used by OCSDF \cite{bethune2023ocsdf}, summarized by the cAUC area, the normalized area under the cAUC curve from $\eps=0$ to $72/255$. Detectors are compared by certified AUROC, with the median certified radius and the median $T_R$ as diagnostics. Appendix~\ref{app:results} reports metrics at fixed operating points. We also check whether the measured gain of the network $v$ exceeds its declared bound $L_{\mathrm{pre}}$. Paired comparisons use two-sided Wilcoxon signed-rank tests over matched class--seed runs with Holm's correction \cite{holm1979sequential}, and differences that do not survive the correction are reported as inconclusive.

\subsection{Soundness and Tightness}
\label{subsec:exp-soundness}

All $150$ encoder runs on both Fashion-MNIST and CIFAR-10 reach a valid positive-radius boundary. On CIFAR-100, the attack evaluation covers every fifth fine class, which gives $20$ classes, three seeds, and eleven configurations, or $660$ runs and $66{,}000$ evaluated inputs. The configurations are the five encoders, BRO and LOT with the clean loss, and the two OCSDF versions with BRO and with LOT. Every run has a valid boundary.

The attacks find no decision change inside a certified radius in any of the $15{,}000$ Fashion-MNIST evaluations, the $15{,}000$ CIFAR-10 evaluations, the OCSDF evaluations, or the $66{,}000$ CIFAR-100 evaluations. The two attacks complement each other. On the inputs where both succeed for the Cayley models, FMN finds the smaller radius in $2414$ of $2489$ cases on CIFAR-10 and $1138$ of $1216$ cases on Fashion-MNIST, so combining them gives an even stronger upper bound on the true radius.

For the orthogonal encoders, the median $T_R$ ranges from $0.84$ to $0.90$ on CIFAR-10, from $0.80$ to $0.85$ on CIFAR-100, and from $0.55$ to $0.66$ on Fashion-MNIST. The certificate therefore reaches most of the smallest attack-found radius on the two CIFAR datasets and more than half of it on Fashion-MNIST. To locate the remaining slack, we measure at each attack-found decision change how much of each step's certified allowance the perturbation actually uses. On CIFAR-10, it uses $90\%$ to $94\%$ of the encoder allowance and $93\%$ to $95\%$ of the kernel-side allowance, so little slack is left in either step. On Fashion-MNIST, it uses $67\%$ to $79\%$ of the encoder allowance and $79\%$ to $83\%$ of the kernel-side allowance. So, both steps contribute to the lower tightness on Fashion-MNIST, the encoder step slightly more.

\subsection{Choice of Certifiable Encoder}
\label{subsec:exp-backbones}

Table~\ref{tab:backbones} compares the five encoders. The four orthogonal encoders are close to each other, and BRO has the largest cAUC area on CIFAR-10 and CIFAR-100. On CIFAR-10, its area is $0.799$ against $0.793$ for LOT, with the same clean AUROC, and it is about $0.03$ above Cayley and SOC. On CIFAR-100, its area is $0.736$ against $0.727$ for LOT, and it is ahead of every other encoder in clean AUROC and in certified AUROC at every budget. All these differences are significant after Holm correction. On Fashion-MNIST, BRO and LOT are tied, with a cAUC area of $0.956$ for both, and LOT is slightly ahead at the largest budget, with $0.933$ against $0.929$.

\begin{table}[t]
\caption{Comparison of the five encoders, mean over $30$ class--seed runs on CIFAR-10 and Fashion-MNIST and $300$ on CIFAR-100. $\tilde R_{\mathrm{cert}}$ is the median certified radius, and the last column is the training time per step. Bold marks the best value.}
\label{tab:backbones}
\centering
\small
\setlength{\tabcolsep}{4pt}
\begin{tabular}{@{}lccccc@{}}
\toprule
Encoder & AUROC & cAUC$_{72}$ & Area & $\tilde R_{\mathrm{cert}}$ & ms/step \\
\midrule
\multicolumn{6}{@{}l}{\emph{CIFAR-10}} \\
BRO    & \textbf{0.858} & \textbf{0.736} & \textbf{0.799} & 0.984 & 24.7 \\
LOT    & \textbf{0.858} & 0.725 & 0.793 & 0.947 & 110.0 \\
SOC    & 0.833 & 0.708 & 0.771 & \textbf{0.990} & 134.5 \\
Cayley & 0.841 & 0.698 & 0.772 & 0.873 & 77.5 \\
AOL    & 0.778 & 0.484 & 0.624 & 0.471 & 19.5 \\
\midrule
\multicolumn{6}{@{}l}{\emph{CIFAR-100}} \\
BRO    & \textbf{0.819} & \textbf{0.651} & \textbf{0.736} & 1.058 & 25.7 \\
LOT    & 0.812 & 0.640 & 0.727 & 0.981 & 111.9 \\
SOC    & 0.800 & 0.638 & 0.720 & 0.892 & 140.8 \\
Cayley & 0.810 & 0.594 & 0.704 & \textbf{1.096} & 73.5 \\
AOL    & 0.758 & 0.420 & 0.584 & 0.402 & 18.3 \\
\midrule
\multicolumn{6}{@{}l}{\emph{Fashion-MNIST}} \\
BRO    & \textbf{0.981} & 0.929 & \textbf{0.956} & 0.986 & 46.8 \\
LOT    & 0.979 & \textbf{0.933} & \textbf{0.956} & \textbf{1.183} & 377.2 \\
SOC    & 0.968 & 0.905 & 0.935 & 1.003 & 537.7 \\
Cayley & 0.980 & 0.919 & 0.950 & 0.873 & 308.0 \\
AOL    & 0.950 & 0.827 & 0.884 & 0.659 & 30.9 \\
\bottomrule
\end{tabular}
\end{table}

AOL shows that a valid bound is not enough. Its bound holds, yet it is the weakest encoder on every dataset. Its cAUC area is $0.07$ to $0.18$ below that of BRO, and its certified AUROC at $72/255$ is $0.10$ to $0.25$ below. The cause is contraction. The measured gain of $v$ is only $53\%$ of its declared bound on CIFAR-10 and $47\%$ on Fashion-MNIST, against $93\%$ to $97\%$ and $72\%$ to $85\%$ for the orthogonal encoders. The certificate must assume the full bound, so an attack-found decision change uses only $36\%$ to $50\%$ of the encoder allowance of AOL, and its median $T_R$ is only $0.27$ to $0.40$. Its median certified radius on CIFAR-10 is $0.47$, against $0.87$ to $0.99$ for the orthogonal encoders.

Averaged over the three datasets, BRO has the largest cAUC area, $0.830$ against $0.825$ for LOT. It also trains four to eight times faster than LOT, while inference costs about $7\,\mu$s per image for both. We therefore use BRO as the default encoder and report LOT alongside it.

\subsection{Contribution of the Certificate Steps}
\label{subsec:exp-steps}

\begin{table}[t]
\caption{Median tightness $T_R$ of each certificate route for BRO and LOT with the selected floor $\tau_{\mathrm{sn}}=4$. The global route uses the constant $L_{\mathrm{pre}}/\tau_{\mathrm{sn}}$, and the per-input routes use the bound of Proposition~\ref{prop:dw}. The final certificate is the intersection of the three per-input intervals.}
\label{tab:routes}
\centering
\small
\setlength{\tabcolsep}{3pt}
\begin{tabular}{@{}lcccccc@{}}
\toprule
 & \multicolumn{2}{c}{CIFAR-10} & \multicolumn{2}{c}{CIFAR-100} & \multicolumn{2}{c}{F-MNIST} \\
\cmidrule(lr){2-3}\cmidrule(lr){4-5}\cmidrule(l){6-7}
Route & BRO & LOT & BRO & LOT & BRO & LOT \\
\midrule
Global, RBF metric        & 0.876 & 0.887 & 0.833 & 0.818 & 0.575 & 0.629 \\
Per-input, RBF metric     & 0.876 & 0.887 & 0.833 & 0.820 & 0.575 & 0.629 \\
Per-input, spherical cap  & 0.886 & 0.900 & 0.848 & 0.839 & 0.601 & 0.656 \\
Per-input, local gradient & 0.438 & 0.447 & 0.590 & 0.531 & 0.429 & 0.463 \\
Final certificate         & 0.886 & 0.900 & 0.848 & 0.839 & 0.602 & 0.658 \\
\bottomrule
\end{tabular}
\end{table}

Table~\ref{tab:routes} shows how much each step of the certificate contributes. With the selected floor, the global encoder bound already gives a tight certificate, and the per-input bound of Proposition~\ref{prop:dw} adds almost nothing to it. The reason is that most pre-normalization vectors are shorter than the floor, $92\%$ of them on CIFAR-10 and more than $99\%$ on Fashion-MNIST for BRO, and for these vectors the factor $1/\tau_{\mathrm{sn}}$ of the global bound is exact (Section~\ref{subsec:method-encoder}). The per-input bound matters when the floor is small. With $\tau_{\mathrm{sn}}=0.05$, almost every vector is longer than the floor. The global bound then certifies only about $2\%$ of the attack-found radius, and the certificate with the per-input bound reaches a median tightness of $0.50$ on CIFAR-10 and $0.35$ on Fashion-MNIST (Appendix~\ref{app:setup}). Selecting the floor on validation data raises these values to $0.89$ and $0.60$.

The two refinements from the RBF geometry add a little more. The spherical cap improves the median tightness by $0.01$ to $0.03$ and gives the final certificate for most inputs. The local-gradient interval is weaker at the median, because it bounds the contribution of each support feature separately, but it is the tightest route for a few inputs, so the final certificate on Fashion-MNIST is slightly above the spherical cap alone.

\subsection{Architecture versus Robust Training}
\label{subsec:exp-loss}

\begin{table}[t]
\caption{cAUC area with the clean loss alone and with the certified-area loss added, mean over the matched class--seed runs. The last column states whether the difference survives Holm correction.}
\label{tab:loss}
\centering
\small
\setlength{\tabcolsep}{4pt}
\begin{tabular}{@{}llcccc@{}}
\toprule
Dataset & Encoder & Clean & Cert.-area & $\Delta$ & Significant \\
\midrule
CIFAR-10      & BRO & 0.797 & 0.799 & $+0.002$ & no \\
Fashion-MNIST & BRO & 0.952 & 0.956 & $+0.004$ & yes \\
CIFAR-100     & BRO & 0.734 & 0.736 & $+0.002$ & no \\
CIFAR-100     & LOT & 0.726 & 0.727 & $+0.001$ & no \\
\bottomrule
\end{tabular}
\end{table}

To separate the contribution of the encoder architecture from that of robust training, we train the same encoders with the original clean margin loss of DLM-SVDD alone, without the certified-area term, and compare them with our certified-area training, keeping all other settings fixed. Table~\ref{tab:loss} shows that the architecture accounts for almost all of the certified performance. Trained with the clean loss alone, BRO already reaches a cAUC area of $0.797$ on CIFAR-10 and $0.952$ on Fashion-MNIST, close to the $0.799$ and $0.956$ obtained with the certified-area loss, and  above the $0.624$ and $0.884$ of AOL.

 With the selected floor, the certified-area loss adds only a small refinement. The cAUC area is higher with it in all four comparisons, but only by $0.001$ to $0.004$, and the gain remains significant after Holm's correction for multiple comparisons (Section~\ref{subsec:exp-setup}) only on Fashion-MNIST. The loss costs no clean accuracy, since the clean AUROC is also slightly higher with it in all four comparisons. The median certified radius changes little with it. We keep the loss because it does not hurt and helps slightly, but the choice of encoder matters far more than the choice of loss.

\subsection{Comparison with OCSDF and Randomized Smoothing}
\label{subsec:exp-baselines}

We compare certified DLM-SVDD with four baselines under the same classes, seeds, budgets, and test subsets, and all except median smoothing also under the same attacks. The original OCSDF \cite{bethune2023ocsdf} is trained on normal data and synthetic negatives. To match our supervision, we also construct a variant that adds the same labeled anomalies to the negative side of its loss. Both OCSDF versions use the BRO encoder with a scalar output. Their certificates remain valid because the network is still $1$-Lipschitz, although the guarantee that OCSDF learns a signed distance function no longer applies strictly to the variant. The third baseline is a certified binary classifier \cite{tsuzuku2018margin}, the BRO encoder with a linear output, trained with a hinge loss on the normal data and the same labeled anomalies. The fourth baseline is median smoothing \cite{chiang2020median} applied after training to a DLM-SVDD detector with an unconstrained ResNet-50 encoder. We test $\sigma\in\{0.12,0.25,0.50\}$ and select $\sigma=0.12$ on the validation split. Appendix~\ref{app:setup} gives the settings of all four.

\begin{table}[t]
\caption{Comparison with the baselines, all with the BRO encoder except median smoothing, which uses ResNet-50. $\tilde R_{\mathrm{cert}}$ is the median certified radius over the attacked inputs, and $\tilde R_{\mathrm{flip}}$ is the median attack-found radius over the inputs on which an attack succeeds. Bold marks the best value.}
\label{tab:baselines}
\centering
\small
\setlength{\tabcolsep}{3.5pt}
\begin{tabular}{@{}lccccc@{}}
\toprule
Method & AUROC & cAUC$_{72}$ & Area & $\tilde R_{\mathrm{cert}}$ & $\tilde R_{\mathrm{flip}}$ \\
\midrule
\multicolumn{6}{@{}l}{\emph{CIFAR-10}} \\
DLM-SVDD (ours)     & \textbf{0.858} & \textbf{0.736} & \textbf{0.799} & 0.984 & 0.865 \\
OCSDF               & 0.629 & 0.371 & 0.496 & 1.499 & 1.096 \\
OCSDF with labels   & 0.845 & 0.090 & 0.435 & 0.175 & 0.226 \\
Binary classifier & 0.853 & 0.410 & 0.646 & 0.292 & 0.388 \\
Median smoothing    & 0.807 & 0.084 & 0.412 & 0.244 & -- \\
\midrule
\multicolumn{6}{@{}l}{\emph{CIFAR-100}} \\
DLM-SVDD (ours)     & \textbf{0.819} & \textbf{0.651} & \textbf{0.736} & 1.058 & 0.905 \\
OCSDF               & 0.683 & 0.232 & 0.441 & 0.583 & 0.710 \\
OCSDF with labels   & 0.742 & 0.166 & 0.414 & 0.307 & 0.353 \\
Binary classifier & 0.782 & 0.430 & 0.610 & 0.433 & 0.516 \\
Median smoothing & 0.789 & 0.093 & 0.403 & 0.272 & -- \\
\midrule
\multicolumn{6}{@{}l}{\emph{Fashion-MNIST}} \\
DLM-SVDD (ours)     & 0.981 & \textbf{0.929} & \textbf{0.956} & 0.986 & 1.408 \\
OCSDF               & 0.866 & 0.798 & 0.833 & 2.472 & 1.106 \\
OCSDF with labels   & 0.982 & 0.918 & 0.950 & 1.234 & 1.263 \\
Binary classifier & \textbf{0.984} & 0.890 & 0.945 & 0.638 & 1.079 \\
Median smoothing    & 0.940 & 0.350 & 0.697 & 0.310 & -- \\
\bottomrule
\end{tabular}
\end{table}

Table~\ref{tab:baselines} shows that certified DLM-SVDD gives the largest certified AUROC on the two natural-image datasets. On CIFAR-10, its cAUC area is $0.799$, against $0.496$ for OCSDF and $0.435$ for the supervision-matched variant. On CIFAR-100 the advantage is similar, with $0.736$ against $0.441$ and $0.414$, and after averaging the seeds within each class, certified DLM-SVDD has a higher certified AUROC than the supervision-matched variant on all $100$ one-class tasks ($p\approx3.9\times10^{-18}$). The two versions of OCSDF fail in different ways. The original OCSDF has large certified radii but separates anomalies from normal inputs poorly, with a clean AUROC of $0.629$ on CIFAR-10, so its decisions are hard to change but often wrong. Adding the labeled anomalies raises its clean AUROC to $0.845$, close to our $0.858$, but makes it much easier to attack. On CIFAR-10, the attacks change every one of its decisions, at a median radius of $0.226$ against $0.865$ for DLM-SVDD, and its certified AUROC at $72/255$ falls to $0.090$. Its certificate stays close to the attack-found radius, with a median tightness of about $0.78$, but it covers only small perturbations. The two medians in the table are over different inputs, so $\tilde R_{\mathrm{cert}}$ can exceed $\tilde R_{\mathrm{flip}}$ without any violation. On Fashion-MNIST the two methods are close, and no difference between them is significant after Holm correction. Certified DLM-SVDD has the larger mean cAUC area, $0.956$ against $0.950$, but the supervision-matched variant is ahead in $8$ of the $10$ classes and has the larger median certified radius.  The attack-found radius of certified DLM-SVDD is larger, $1.408$ against $1.263$, and its certificate is less tight.  The binary classifier has a similar clean AUROC on CIFAR-10 and Fashion-MNIST, but its certified AUROC at $72/255$ is lower on all three datasets, and each difference is significant after Holm correction. The LOT encoder gives the same conclusions, with cAUC areas of $0.793$ for certified DLM-SVDD, $0.485$ for OCSDF, and $0.404$ for the supervision-matched variant on CIFAR-10, $0.727$, $0.436$, and $0.390$ on CIFAR-100, and $0.956$, $0.828$, and $0.955$ on Fashion-MNIST.

Median smoothing costs much of the detector's accuracy. The unconstrained ResNet-50 detector reaches a clean AUROC of $0.982$ on CIFAR-10 and $0.985$ on Fashion-MNIST, but after smoothing its AUROC falls to $0.807$ and $0.940$, and its certified AUROC at $72/255$ falls to $0.084$ and $0.350$. Its median certified radius, $0.244$ on CIFAR-10 and $0.310$ on Fashion-MNIST, is also smaller than that of certified DLM-SVDD, even though it holds only with probability $1-10^{-3}$ and needs $10^4$ forward passes per input instead of one. The same holds for CIFAR-100 (Table~\ref{tab:baselines}). This is a negative result for smoothing applied after training. Training the base model for the noise can improve smoothing \cite{salman2019smoothadv}, but this is outside our comparison.

\section{Discussion and Limitations}
\label{sec:discussion}

We close by discussing the main limitations of our approach and the directions they suggest for future work.
\newcommand{\parag}[1]{{\em #1.}}

\parag{Cost of a certifiable encoder}
Using a certifiable encoder has a cost in clean accuracy. On CIFAR-10, the certifiable BRO encoder reaches a clean AUROC of $0.858$, whereas the same detector with an unconstrained ResNet-50 encoder, pretrained on ImageNet, reaches $0.982$, and the gap is much smaller on Fashion-MNIST. With our architecture and no constraint, the clean AUROC is only $0.771$ (Table~\ref{tab:unconstrained}). Closing the gap requires more expressive Lipschitz encoders, and our results suggest that avoiding contraction matters as much as the bound itself.

\parag{Conservatism of the certificate}
Certificates reach $80\%$ to $90\%$ of the smallest attack-found radius on the CIFAR datasets and $55\%$ to $66\%$ on Fashion-MNIST. On Fashion-MNIST, the encoder step leaves slightly more slack than the kernel step, and the encoder bound is a product of per-layer bounds. Tighter end-to-end bounds for the encoder would hence improve the certificate directly, without changing the kernel steps.

\parag{Perturbation norm}
Our guarantees cover $\ell_2$ perturbations. They transfer to $\ell_1$ unchanged, but the transfer to $\ell_\infty$ loses a factor of $\sqrt d$, and a useful $\ell_\infty$ certificate would need an encoder bound in that norm.  Attacks that build a new input in the problem space \cite{pierazzi2020intriguing}, such as mimicry attacks, can be large in every norm, and certificates against them are still open.

\parag{Scope of the evaluation}
The labeled anomalies in our main protocol come from the same classes as the test anomalies. With labeled anomalies from a single class (Appendix~\ref{app:results}), certified DLM-SVDD keeps the largest cAUC area on the unseen classes of CIFAR-10 and CIFAR-100, and OCSDF with labels is ahead on Fashion-MNIST. The certificate guarantees that a decision is stable, not that it is correct under such distribution shift. The certificate also assumes the exact RBF kernel and that rounding in the forward pass does not change a decision, and our comparison with smoothing covers only smoothing applied after training.

\section{Conclusion}
\label{sec:conclusion}

We have shown that the existing decision rule of DLM-SVDD can be certified as it is, without replacing its score, and that the certificate gives each input its own guaranteed radius. Because the score is a distance to an explicit sphere in the RKHS, only the encoder needs a separate Lipschitz bound, and a single forward pass yields a score interval that certifies the decision at every threshold outside it and lower-bounds the worst-case AUROC. Two choices make this guarantee strong: an encoder that is Lipschitz by construction without contracting its representation, and a floor of the final normalization that is selected on validation data, which raises the certified AUROC at every budget. With them, certified DLM-SVDD reaches the highest certified AUROC on CIFAR-10 and CIFAR-100 among the methods we compare, and no attack violated its certificates. In fact, detectors with a clear geometric decision rule can be certified without being rebuilt around a new score. Natural next steps are tighter end-to-end encoder bounds, certificates for other perturbation norms, and extensions to other kernel and distance-based detectors.

\section*{Ethical Considerations}
This work develops a defense that certifies that the decisions of an anomaly detector cannot be changed by bounded input perturbations. The attacks we use are standard published methods, and we apply them only to measure how close our certificates come to the true robustness of the detector. All experiments use public benchmark datasets and involve no human subjects or personal data. Our certificates cover bounded perturbations of a given input, not distribution shift or unseen types of anomalies, and deploying a certified detector should not be taken as a guarantee against these threats.

\section*{Open Science}
All code needed to reproduce the reported experiments is archived on Zenodo:

\url{https://doi.org/10.5281/zenodo.25567218}

The archive contains the implementation of the certifier and the certifiable encoders, the training of certified DLM-SVDD, the attacks used for the soundness and tightness evaluation, the OCSDF, binary-classifier, and median-smoothing baselines, the ablation of the floor of the normalization, the experiments with held-out anomaly classes and with unconstrained encoders, and the scripts that run each experiment and produce its reports, with the settings of all reported runs fixed in the scripts and the commands given in the README. The preliminary screening of $p$ and $\nu$ used an earlier version of the pipeline and is not included. All datasets are public benchmarks and are downloaded by the provided scripts rather than redistributed. Trained model checkpoints are not included because of their size, but every model can be retrained with the provided code.

\section*{LLM Usage Considerations}
LLMs were used for editorial purposes in this manuscript, including assistance with editing and presentation. All outputs were inspected by the authors to ensure accuracy and originality.
Beyond editorial assistance, LLMs were used in two further ways. First, LLMs assisted with exploring and deriving some intermediate theoretical steps. The authors subsequently developed, simplified, and independently verified these steps, and take full responsibility for every theoretical result and proof in the paper. Second, LLMs were used to debug experimental code and to prepare the repository-ready version of the code released with this paper. All experimental results were produced by running the code, and no LLM output was used as experimental evidence. LLMs are not part of the proposed method or of any evaluated detector.

\section*{Acknowledgment}
This work was supported by the TÜBİTAK 2232-A Program, Project No. 125C967. We also thank the anonymous reviewers of SaTML 2027 for their constructive feedback, which helped improve the final version of this paper.

\appendix

\section{Notation}
\label{app:notation}

Table~\ref{tab:notation} lists the symbols used in the paper, grouped by where they are introduced.

\begin{table*}[t]
\caption{Notation used in the paper.}
\label{tab:notation}
\centering
\small
\renewcommand{\arraystretch}{1.1}
\begin{tabular}{@{}ll@{\hspace{2em}}ll@{}}
\toprule
\multicolumn{2}{@{}l}{\emph{Detector and threat model}} & \multicolumn{2}{l}{\emph{Certificate}} \\
\midrule
$x$, $\mathcal X$, $d$ & input, input domain, input dimension & $g(x)$, $m(x)$ & signed distance to the sphere, margin \\
$s(x)$, $f(x)$ & anomaly score, squared score & $h_\gamma$ & RKHS distance as a function of feature distance \\
$\lambda$ & decision threshold ($\lambda=r$ for DLM-SVDD) & $v$, $N$ & network before normalization, safe normalization \\
$\hat y(x)$, $y(x)$ & decision, true label & $\tau_{\mathrm{sn}}$ & floor of the safe normalization \\
$\eps$, $\delta$ & budget, perturbation & $R(x)$ & length of the pre-normalization vector \\
$\mathcal S_\eps(x)$ & admissible perturbations & $L_m$, $L_{\mathrm{pre}}$ & Lipschitz constant of layer $m$, their product \\
$R_{\mathrm{true}}(x)$ & smallest decision-changing perturbation & $L_\phi(x,\eps)$ & Lipschitz constant of the encoder \\
$R_{\mathrm{cert}}(x)$ & certified radius & $\Delta(x,\eps)$ & largest movement of the feature vector \\
$R_{\mathrm{flip}}(x)$ & smallest attack-found perturbation & $\theta$, $F$ & angle between $\Phi(z)$ and $C$, squared score as a function of it \\
$T_R(x)$ & tightness $R_{\mathrm{cert}}/R_{\mathrm{flip}}$ & $\alpha(\Delta)$ & largest angle by which $\Phi(z)$ can rotate \\
$[\ell,u]$ & certified score interval & $d_j$ & distance to the $j$-th support feature \\
$B(x,\eps)$ & bound on the change in score & $g_\gamma$, $L_{\mathrm{loc}}$ & kernel slope, local-gradient constant \\
$\mathrm{cAUC}_\eps$ & certified AUROC & $\kappa_u$ & factor from $\ell_u$ to $\ell_2$ budgets \\
$\mathrm{AUROC}^{\mathrm{wc}}_\eps$ & worst-case AUROC & $\mathcal L_{\mathrm{area}}$ & certified-area loss \\
\midrule
\multicolumn{2}{@{}l}{\emph{DLM-SVDD}} & \multicolumn{2}{l}{\emph{Certified-area loss}} \\
\midrule
$\phi_\omega$, $z$, $d_z$ & encoder, feature vector, feature dimension & $d_{\mathrm{AN}}$ & score gap of an anomaly--normal pair \\
$k$, $\gamma$ & RBF kernel, bandwidth & $\hat R_{\mathrm{AN}}$ & smoothed certified radius of the pair \\
$\Phi$, $\mathcal H_k$ & kernel feature map, RKHS & $K$, $\eps_{\max}$ & number of budgets, largest budget \\
$C$, $c$ & center of the sphere, its norm & $T$ & temperature of the sigmoid \\
$r$, $\rho$ & radius, training margin & & \\
$\alpha_j$, $a_j$, $t_j$ & dual weights, signed weights, labels & & \\
$p$, $\nu$ & penalty exponent, margin weight & & \\
\bottomrule
\end{tabular}
\end{table*}

\section{DLM-SVDD Formulation}
\label{app:dlmsvdd}

\paragraph{Primal problem}
For a fixed encoder, the large-margin $\ell_p$-SVDD boundary \cite{arashloo2024lpsvdd} solves
\begin{align*}
\min_{r,C,\rho,\xi}\quad & r^2-\nu\rho^2+c_1\sum_{i\in I_N}\xi_i^{\,p}+c_2\sum_{l\in I_A}\xi_l^{\,p}\\
\text{s.t.}\quad & \|\Phi(z_i)-C\|_{\mathcal H_k}^2\le r^2-\rho^2+\xi_i,\quad i\in I_N,\\
& \|\Phi(z_l)-C\|_{\mathcal H_k}^2\ge r^2+\rho^2-\xi_l,\quad l\in I_A,\\
& \xi_j\ge0\ \text{for all } j,
\end{align*}
where the slack variables $\xi_j$ measure violations of the two boundaries, $p>1$ sets how strongly large violations are penalized, $c_1,c_2>0$ weight the two classes, and $\nu$ weights the margin.

\paragraph{Dual problem}
With $q=p/(p-1)$, $\bar c_1=(1-1/p)(c_1p)^{-1/(p-1)}/2^q$, $\bar c_2=(1-1/p)(c_2p)^{-1/(p-1)}/2^q$, the kernel matrix $K_\omega$ with entries $k(z_j,z_{j'})$, and the label vector $t\in\{\pm1\}^n$, the dual problem is
\begin{align*}
\min_{\alpha}\quad & \bar c_1\|\alpha\odot(\mathbf 1+t)\|_q^q+\bar c_2\|\alpha\odot(\mathbf 1-t)\|_q^q
+(\alpha\odot t)^\top K_\omega(\alpha\odot t)\\
\text{s.t.}\quad & \alpha\ge0,\qquad \mathbf 1^\top\alpha=\nu,\qquad t^\top\alpha=1,
\end{align*}
where $\odot$ denotes elementwise multiplication. The two equality constraints give $\sum_{i\in I_N}\alpha_i=(\nu+1)/2$ and $\sum_{l\in I_A}\alpha_l=(\nu-1)/2$, which requires $\nu\ge1$, and they imply $\sum_j a_j=1$ for $a_j=\alpha_jt_j$. The dual is solved with the Frank--Wolfe algorithm \cite{jaggi2013frankwolfe, arashloo2024lpsvdd}, and the center is $C=\sum_j a_j\Phi(z_j)$.

\paragraph{Recovering the radius and margin}
At the optimum, the slacks satisfy $\xi_i=(\alpha_i/(c_1p))^{1/(p-1)}$ and $\xi_l=(\alpha_l/(c_2p))^{1/(p-1)}$. Let $n_N'$ and $n_A'$ be the numbers of normal and anomalous training samples with nonzero weight, and define the averages
\begin{align*}
F_N&=\frac{1}{n_N'}\sum_{\substack{i\in I_N\\ \alpha_i\neq0}}\bigl(f(x_i)-\xi_i\bigr),\\
F_A&=\frac{1}{n_A'}\sum_{\substack{l\in I_A\\ \alpha_l\neq0}}\bigl(f(x_l)+\xi_l\bigr).
\end{align*}
Then
\[
r^2=\tfrac12\bigl(F_N+F_A\bigr),\qquad 2\rho^2=F_A-F_N .
\]

\paragraph{Encoder update}
With $r$ and $\rho$ fixed, and the center $C$ kept at the support features stored after the last boundary fit, the encoder is updated by gradient descent on a softened hinge loss. With the inner and outer boundaries $b_N=r^2-\rho^2$ and $b_A=r^2+\rho^2$ and the softplus function $\psi(u)=\log(1+e^u)$, a smooth version of the hinge $\max(0,u)$, the clean loss on a batch with normal samples $\mathcal N$ and anomalies $\mathcal A$ is
\[
\mathcal L_{\mathrm{clean}}
=\frac{1}{|\mathcal N|}\sum_{i\in\mathcal N}\psi\bigl(f(x_i)-b_N\bigr)
+\frac{1}{|\mathcal A|}\sum_{l\in\mathcal A}\psi\bigl(b_A-f(x_l)\bigr),
\]
where $f$ is evaluated with the current encoder. It moves normal samples below the inner boundary and anomalies above the outer one, as the margin-violation loss of \cite{saei2026dlmsvdd} does, but with a smooth gradient.

\section{Proofs for Section~\ref{sec:method}}
\label{app:proofs}

\begin{proof}[Proof of Proposition~\ref{prop:dw}]
The proof has two parts, the bound itself and its monotonicity.

For the bound, the global constant holds for every input and budget by Lemma~\ref{lem:safe-norm}, which covers the second case. For the first case, let $a=v(x)$ and $b=v(x+\delta)$ be the pre-normalization vectors before and after the perturbation. The first has length $R(x)$. The second can be shorter by at most $L_{\mathrm{pre}}\eps$, so its length is at least $R(x)-L_{\mathrm{pre}}\eps$, which is larger than $\tau_{\mathrm{sn}}$ by assumption. Both vectors are therefore longer than $\tau_{\mathrm{sn}}$, and $N$ divides each by its own length. For such vectors, the Dunkl--Williams inequality \cite{dunkl1964norm}, which holds in any inner product space, bounds their distance after normalization,
\[
\Bigl\|\frac{a}{\|a\|_2}-\frac{b}{\|b\|_2}\Bigr\|_2\le\frac{2\|a-b\|_2}{\|a\|_2+\|b\|_2}.
\]
The numerator is at most $2L_{\mathrm{pre}}\|\delta\|_2$, and the denominator is at least $2R(x)-L_{\mathrm{pre}}\eps$, which gives the stated constant. This constant is smaller than the global one, because the denominator is larger than $2\tau_{\mathrm{sn}}$.

For monotonicity, in the first case the product $L_\phi(x,\eps)\,\eps$ grows with $\eps$, since its numerator $2L_{\mathrm{pre}}\eps$ grows and its denominator $2R(x)-L_{\mathrm{pre}}\eps$ shrinks. In the second case, the product $L_{\mathrm{pre}}\eps/\tau_{\mathrm{sn}}$ also grows with $\eps$. When $\eps$ grows past the point where the first case stops applying, the constant switches to the larger global one, so the product jumps up rather than down. Hence it never decreases.
\end{proof}

\begin{proof}[Proof of Proposition~\ref{prop:cap}]
The proof has three steps.

First, we bound how far the mapped feature vector can rotate. Let $w$ and $w'$ be the mapped features before and after the perturbation. The feature vector moves by at most $\Delta=\Delta(x,\eps)$, so by Lemma~\ref{lem:rbf-metric} the two mapped vectors are at distance at most $h_\gamma(\Delta)$. Both have unit length, and for unit vectors the distance and the angle between them are related by
\[
\|w'-w\|_{\mathcal H_k}^2=2-2\cos\angle(w,w').
\]
A distance of at most $h_\gamma(\Delta)$ therefore means an angle of at most $\alpha$.

Second, we turn this rotation into a bound on the score. Angles between unit vectors obey the triangle inequality, so the angle between $w'$ and $C$ differs from $\theta$ by at most $\alpha$, and it stays between $0$ and $\pi$. The perturbed score is $F$ evaluated at this new angle, and $F$ is increasing, so the score lies between $F$ at the smallest and at the largest possible angle. This is the stated interval.

Third, we show that the interval is contained in the one of Theorem~\ref{thm:main}. Each end of the interval is the score of a unit vector that lies in the plane of $w$ and $C$ and is rotated from $w$ by at most $\alpha$. Such a vector is within distance $h_\gamma(\Delta)$ of $w$, so by the reverse triangle inequality its distance to $C$ is within $h_\gamma(\Delta)$ of $s(x)$. After taking square roots, both ends therefore lie inside the interval of Theorem~\ref{thm:main}. Finally, the interval widens as $\eps$ grows, because $\Delta$ and $\alpha$ do not decrease.
\end{proof}

\begin{proof}[Proof of Proposition~\ref{prop:grad}]
The idea is to bound the slope of the score along the path of the perturbation. As a function of the feature vector $w$, the squared score is $f(w)=1-2\sum_ja_je^{-\gamma\|w-z_j\|_2^2}+c^2$. Differentiating each kernel term shows that the gradient has length at most
\[
\|\nabla f(w)\|_2\le2\sum_j|a_j|\,g_\gamma\bigl(\|w-z_j\|_2\bigr),
\]
so the slope near $w$ depends only on the distances from $w$ to the support features.

Now let $z$ and $z'$ be the feature vectors before and after the perturbation, so that $z'$ is within $\Delta=\Delta(x,\eps)$ of $z$. Every point on the straight line between them is also within $\Delta$ of $z$, so its distance to each support feature $z_j$ differs from $d_j$ by at most $\Delta$. The line lies in the unit ball, and so do the support features, so this distance is also at most $2$. Each distance therefore lies in $I_j(\Delta)$, and the slope along the whole line is at most $L_{\mathrm{loc}}(x,\Delta)$. The score cannot change by more than this slope times the length of the line, which is at most $\Delta$, and this gives the stated bound. Finally, each interval $I_j(\Delta)$ grows with $\Delta$, so $L_{\mathrm{loc}}(x,\Delta)$ does not decrease.
\end{proof}

\section{Other Input Norms}
\label{app:norms}

The kernel steps of the certificate do not depend on how the input perturbation is measured, and only the encoder bound does. For $u\ge1$, an $\ell_u$ ball of radius $\eps$ in $\mathbb R^d$ lies inside the $\ell_2$ ball of radius $\kappa_u\eps$, where $\kappa_u=d^{\max\{0,\,1/2-1/u\}}$. Any $\ell_2$ certificate at budget $\kappa_u\eps$ is therefore an $\ell_u$ certificate at budget $\eps$, and the certified $\ell_u$ radius is at least $R_{\mathrm{cert}}(x)/\kappa_u$. For $\ell_1$ perturbations $\kappa_1=1$, so every $\ell_2$ certificate holds unchanged, while for $\ell_\infty$ perturbations $\kappa_\infty=\sqrt d$, which makes the transfer loose for high-dimensional inputs. A sharper bound of the encoder in the target norm would replace $\kappa_u$ without changing the kernel steps.

\section{Certification Procedure}
\label{app:algorithm}

Algorithm~\ref{alg:certify} summarizes how the certificate of Section~\ref{sec:method} is computed for one input.

\begin{algorithm}[t]
\caption{Certifying one input}
\label{alg:certify}
\begin{algorithmic}[1]
\REQUIRE input $x$, trained detector, budgets $\eps_1,\dots,\eps_K$
\STATE Run the encoder once to get the pre-normalization vector $v(x)$, its length $R(x)$, and the feature vector $z$.
\STATE Compute the distances from $z$ to all support features, and from them the score $s(x)$ and the angle $\theta$.
\FOR{each budget $\eps_k$}
\STATE Compute the Lipschitz constant $L_\phi(x,\eps_k)$ of the encoder from Proposition~\ref{prop:dw}.
\STATE Set the feature displacement $\Delta=\min\{L_\phi(x,\eps_k)\,\eps_k,\,2\}$.
\STATE Compute the intervals of Theorem~\ref{thm:main} and Propositions~\ref{prop:cap} and~\ref{prop:grad} for this $\Delta$, and intersect them.
\ENDFOR
\STATE Find the certified radius by bisection over $\eps$, as the largest budget at which the interval stays on one side of $r$.
\ENSURE certified intervals for all budgets, and the radius $R_{\mathrm{cert}}(x)$
\end{algorithmic}
\end{algorithm}

\section{Experimental Details}
\label{app:setup}

This appendix gives the settings of the certified-area loss, the training, the choice of the floor of the normalization, the evaluation protocol, and the baselines.

\paragraph{Certified-area loss}
The loss of Section~\ref{subsec:method-training} uses the budget grid $\eps_k=(k-\tfrac12)\,\eps_{\max}/K$ for $k=1,\dots,K$, with $\eps_{\max}=32/255$, $K=16$, and $T=0.02$, and $\eps_{\max}$ grows linearly from zero over the first $10$ epochs. During training, $B$ is treated as a constant, so gradients act through the score gaps. Averaged over pairs, the normalized certified radius equals the area under the cAUC curve on $[0,\eps_{\max}]$ divided by $\eps_{\max}$, which is why the loss is a smooth version of one minus this area.

\paragraph{Training}
Fashion-MNIST images are padded to $32\times32$. All five encoders share one macro-architecture with width $16$ and a $64$-dimensional output, and they differ only in how the six convolutions are parameterized. The architecture has three stages. Each stage begins with a $2\times2$ PixelUnshuffle downsampling and contains two stride-one circular $3\times3$ convolutions, each followed by a MaxMin activation. The two convolutions of each stage map $4c\to16$ and $16\to16$ channels in the first stage, $64\to32$ and $32\to32$ in the second, and $128\to64$ and $64\to64$ in the third, where $c$ is the number of input channels. The final $4\times4$ feature map is flattened and mapped from $1024$ to $64$ dimensions by a linear layer whose operator norm is at most one and is computed exactly in double precision, followed by the safe normalization with the floor $\tau_{\mathrm{sn}}=4$.

The DLM-SVDD boundary uses $c_1=c_2=1$. Training runs for $25$ epochs on Fashion-MNIST and CIFAR-10 and $50$ epochs on CIFAR-100. Each epoch first fits the boundary on the current features with $300$ Frank--Wolfe iterations, warm-started from the previous epoch, and then makes one pass of encoder updates with Adam, learning rate $10^{-3}$, weight decay $10^{-5}$, batch size $128$, and gradient clipping at norm $5$. Every two epochs, the model is evaluated on the validation split, and the checkpoint with the highest validation cAUC at $8/255$ is kept, with ties broken by validation AUROC. For the selected encoder, a new boundary is fitted from scratch until the Frank--Wolfe gap is at most $10^{-7}$, and the implementation thresholds the squared score $f$ at the learned $r^2$, which is equivalent to thresholding $s=\sqrt f$ at $r$.

\begingroup
\paragraph{Floor of the normalization}
We treat the floor $\tau_{\mathrm{sn}}$ of the safe normalization as a hyperparameter. We trained the BRO models with six values, $0.05$, $0.5$, $1$, $2$, $4$, and $8$, on all three datasets, while everything else remained the same. Table~\ref{tab:floor} reports the results. We use one floor for all datasets and all encoders. It is the value with the highest validation cAUC at $8/255$, averaged over the three datasets. This is $\tau_{\mathrm{sn}}=4$, with an average of $0.877$, against $0.872$ for $\tau_{\mathrm{sn}}=2$ and $0.868$ for $\tau_{\mathrm{sn}}=8$.

The table also shows what the floor does. With $\tau_{\mathrm{sn}}=0.05$, at most $2\%$ of the pre-normalization vectors of a model are shorter than the floor, so the encoder places almost every vector on the unit sphere. The per-input bound of Proposition~\ref{prop:dw} is then essential. With the global bound alone, the certified radius is only about $2\%$ of the attack-found radius. With $\tau_{\mathrm{sn}}=4$, $92\%$ of the vectors on CIFAR-10 and more than $99\%$ on Fashion-MNIST are shorter than the floor and are only rescaled. For these inputs the factor $1/\tau_{\mathrm{sn}}$ of the global bound is exact, and the per-input bound changes nothing. The certificate is also tighter. The median $T_R$ rises from $0.35$ to $0.60$ on Fashion-MNIST and from $0.50$ to $0.89$ on CIFAR-10. Above the selected value the results change little. Between $\tau_{\mathrm{sn}}=4$ and $\tau_{\mathrm{sn}}=8$, the cAUC area changes by at most $0.013$.

\begin{table}[t]
\caption{Floor $\tau_{\mathrm{sn}}$ of the safe normalization, BRO encoder, mean over all runs. ``Val.'' is the validation cAUC at $8/255$, the selection criterion. The selected floor is in bold.}
\label{tab:floor}
\centering
\footnotesize
\setlength{\tabcolsep}{7pt}
\begin{tabular}{@{}lccccc@{}}
\toprule
$\tau_{\mathrm{sn}}$ & Val. & AUROC & cAUC$_{72}$ & Area & $T_R$ \\
\midrule
\multicolumn{6}{@{}l}{\emph{Fashion-MNIST}}\\
$0.05$ & $.947$ & $.979$ & $.705$ & $.847$ & $.35$ \\
$0.5$ & $.963$ & $.982$ & $.796$ & $.896$ & $.34$ \\
$1$ & $.973$ & $.982$ & $.897$ & $.938$ & $.48$ \\
$2$ & $.976$ & $.981$ & $.929$ & $.954$ & $.61$ \\
$\mathbf{4}$ & $.979$ & $.981$ & $.929$ & $.956$ & $.60$ \\
$8$ & $.976$ & $.978$ & $.935$ & $.956$ & $.67$ \\
\midrule
\multicolumn{6}{@{}l}{\emph{CIFAR-10}}\\
$0.05$ & $.786$ & $.835$ & $.417$ & $.625$ & $.50$ \\
$0.5$ & $.789$ & $.843$ & $.364$ & $.608$ & $.51$ \\
$1$ & $.817$ & $.861$ & $.452$ & $.659$ & $.76$ \\
$2$ & $.845$ & $.869$ & $.642$ & $.758$ & $.84$ \\
$\mathbf{4}$ & $.845$ & $.858$ & $.736$ & $.799$ & $.89$ \\
$8$ & $.825$ & $.837$ & $.732$ & $.786$ & $.88$ \\
\midrule
\multicolumn{6}{@{}l}{\emph{CIFAR-100}}\\
$0.05$ & $.781$ & $.808$ & $.468$ & $.641$ & $.56$ \\
$0.5$ & $.780$ & $.809$ & $.462$ & $.637$ & $.54$ \\
$1$ & $.783$ & $.811$ & $.486$ & $.648$ & $.57$ \\
$2$ & $.795$ & $.816$ & $.557$ & $.685$ & $.70$ \\
$\mathbf{4}$ & $.808$ & $.819$ & $.651$ & $.736$ & $.85$ \\
$8$ & $.802$ & $.811$ & $.670$ & $.741$ & $.83$ \\
\bottomrule
\end{tabular}
\end{table}
\endgroup

\paragraph{Protocol and evaluation details}
A stratified $20\%$ of each training set is held out for validation. The RBF bandwidth is $\gamma=0.25/\mu$, where $\mu$ is the median squared distance between training features at the first boundary fit. Several encoder constructions are implemented in the frequency domain, so the deployed layers are circular convolutions, and the certified bound applies to exactly that operator. We check the bound of every deployed layer numerically, and the largest singular value is at most $0.9999991$. We do not use the classification losses proposed with some constructions, such as the logit annealing loss of BRO. The clean AUROC is computed on the full test set, and the certified AUROC on a fixed balanced subset of $500$ normal and $500$ anomalous test inputs per run. The cAUC area is the trapezoidal area under the cAUC values at $\eps\in\{0,8,16,36,72\}/255$, divided by $72/255$, where the value at $\eps=0$ is the clean AUROC of the same subset with ties counted as wrong. The attack evaluation uses every fifth class on CIFAR-100, which gives $20$ classes. As a check of the paired tests, we also average the seeds within each class and repeat each comparison over classes. Experiments were run on NVIDIA RTX PRO 6000 and RTX 4090 GPUs and on Intel Xeon E5-2630 v3, E5-2620 v2, and E5-2620 CPUs.

\begingroup
\paragraph{Attack settings}
For each input with a finite certificate, the PGD attack first attacks at $0.98R_{\mathrm{cert}}(x)$, and then starts an outward search at $\max\{1/255,\,1.1R_{\mathrm{cert}}(x)\}$ with $60$ steps, $3$ restarts, and a step size of $0.15$ times the current radius. The radius grows by a factor of $1.6$ in each round, for up to $18$ rounds. The inputs without a success receive a stronger pass at the maximum radius $2$, with $120$ steps, $5$ restarts, and a step size of $0.10$ times the radius, and every success is refined with $8$ rounds of bisection. The FMN attack is implemented for the scalar decision of the detector. It adapts its radius within $[10^{-8},2]$, takes normalized gradient steps, and runs for $150$ iterations with each of four settings of its radius step and gradient step, $(0.05,1)$, $(0.05,5)$, $(0.05,10)$, and $(0.30,5)$, annealed by a cosine schedule to $10^{-4}$ and $10^{-5}$, and keeps the smallest successful perturbation. For both attacks, each successful direction is refined for $24$ rounds.
\endgroup

\paragraph{Baselines}
OCSDF uses the hinge Kantorovich--Rubinstein loss and the Newton--Raphson negative sampling of \cite{bethune2023ocsdf}, with the settings of that paper rescaled to our $[0,1]$ pixel range. On Fashion-MNIST, the margin is $0.64$, the regularization weight $200$, and the number of sampling steps $16$, with $40$ training epochs. On CIFAR-10, they are $0.111$, $1000$, and $32$, with $60$ epochs, and CIFAR-100 uses the same settings as CIFAR-10, since both have the same $3\times32\times32$ input size. In all cases, the first $10$ epochs are warm-up epochs without sampling. Training uses RMSprop with batch size $128$ and a linear learning-rate decay, from $10^{-3}$ to $10^{-6}$ on Fashion-MNIST and from $2.5\times10^{-4}$ to $2.5\times10^{-7}$ on CIFAR-10 and CIFAR-100. The deployed score is the negated network output, with threshold zero. Median smoothing uses an ImageNet-pretrained ResNet-50 DLM-SVDD detector trained with the clean loss and then frozen, without any noise during training. At certification time, it adds Gaussian noise with $\sigma\in\{0.12,0.25,0.50\}$, of which $\sigma=0.12$ is selected on the validation split, using $10^4$ samples per input and simultaneous confidence intervals over all budgets at a family-wise failure probability of $10^{-3}$ for each input.  The binary classifier is just the BRO encoder without the final normalization, with an added linear output with a weight vector of unit norm and a bias. It is trained with a class-balanced hinge loss on the normal data and the labeled anomalies, with a margin that grows linearly to $72/255$ over the first $10$ epochs, and with the same training settings and the checkpoint selection of our encoders. Its score $s$ is Lipschitz with the constant $L_{\mathrm{pre}}$, its threshold is zero, and its certified interval is $[s(x)-L_{\mathrm{pre}}\eps,\,s(x)+L_{\mathrm{pre}}\eps]$.

\begingroup
\paragraph{Unconstrained encoders}
To measure the cost of the Lipschitz constraint, we train the same detector with two unconstrained encoders. The first has the architecture of our encoders, with ordinary convolutions and an ordinary linear layer, and is trained with the clean loss and $\tau_{\mathrm{sn}}=0.05$. The second is the ResNet-50 detector of the smoothing baseline, without smoothing. We attack both with $\ell_2$ PGD, with $100$ steps and $3$ starts, on the inputs used for the certified AUROC. Table~\ref{tab:unconstrained} reports the results. With the same architecture, the unconstrained encoder has a lower clean AUROC than BRO on all three datasets, and its AUROC under attack is below the certified AUROC of BRO at every budget. Its certified AUROC is at most $0.001$ at $72/255$, because the product of its layer bounds is large. The ResNet-50 detector has the highest clean AUROC, but on CIFAR-10 an attack at $36/255$ lowers its AUROC to $0.007$.

\begin{table}[t]
\caption{Unconstrained encoders and the certified BRO encoder. The columns $8$ to $72$ give the budget $\eps$ in units of $1/255$. For the unconstrained encoders they report the AUROC under attack, an upper bound on the worst case. For BRO they report the certified AUROC, a lower bound. ResNet-50 on CIFAR-100 uses every fifth class.}
\label{tab:unconstrained}
\centering
\footnotesize
\setlength{\tabcolsep}{5pt}
\begin{tabular}{@{}lccccc@{}}
\toprule
Encoder & Clean & $8$ & $16$ & $36$ & $72$ \\
\midrule
\multicolumn{6}{@{}l}{\emph{Fashion-MNIST}}\\
Unconstrained, same architecture & $.959$ & $.954$ & $.949$ & $.934$ & $.906$ \\
Unconstrained, ResNet-50 & $.985$ & $.927$ & $.842$ & $.505$ & $.089$ \\
BRO (ours), certified & $.981$ & $.975$ & $.970$ & $.956$ & $.929$ \\
\midrule
\multicolumn{6}{@{}l}{\emph{CIFAR-10}}\\
Unconstrained, same architecture & $.771$ & $.756$ & $.741$ & $.701$ & $.628$ \\
Unconstrained, ResNet-50 & $.982$ & $.564$ & $.168$ & $.007$ & $.000$ \\
BRO (ours), certified & $.858$ & $.846$ & $.834$ & $.801$ & $.736$ \\
\midrule
\multicolumn{6}{@{}l}{\emph{CIFAR-100}}\\
Unconstrained, same architecture & $.743$ & $.732$ & $.720$ & $.691$ & $.637$ \\
Unconstrained, ResNet-50 & $.962$ & $.353$ & $.073$ & $.001$ & $.000$ \\
BRO (ours), certified & $.819$ & $.801$ & $.783$ & $.737$ & $.651$ \\
\bottomrule
\end{tabular}
\end{table}
\endgroup

\begingroup
\section{Additional Results}
\label{app:results}

\paragraph{Held-out anomaly classes}
In the main protocol, the labeled anomalies come from all anomaly classes. Here each run uses labeled anomalies from a single class, and on CIFAR-100 from the five classes of one superclass other than that of the normal class. The pool of labeled anomalies has the same size as before, the validation anomalies come from the same class, and the test set keeps all classes. We use every pair of a normal class and a labeled class with three seeds, which gives $270$ runs on Fashion-MNIST, $270$ on CIFAR-10, and $5{,}700$ on CIFAR-100. We compare certified DLM-SVDD with OCSDF with labels and with the certified binary classifier of Section~\ref{subsec:exp-baselines}. Table~\ref{tab:heldout} reports the test anomalies of the labeled class (seen) and of all other classes (unseen) separately.

On the unseen classes of CIFAR-10 and CIFAR-100, certified DLM-SVDD has the largest certified AUROC, and its cAUC area is above that of both baselines for every normal class. On Fashion-MNIST, OCSDF with labels is best on the unseen classes.

\begin{table}[t]
\caption{Held-out anomaly classes, with labeled anomalies from one class only. ``Seen'' are the test anomalies of that class and ``unseen'' those of all other classes. Mean over all runs. Bold marks the best value.}
\label{tab:heldout}
\centering
\footnotesize
\setlength{\tabcolsep}{3.5pt}
\begin{tabular}{@{}lcccccc@{}}
\toprule
 & \multicolumn{3}{c}{Unseen classes} & \multicolumn{3}{c}{Seen class} \\
\cmidrule(lr){2-4}\cmidrule(l){5-7}
Method & AUROC & cAUC$_{72}$ & Area & AUROC & cAUC$_{72}$ & Area \\
\midrule
\multicolumn{7}{@{}l}{\emph{Fashion-MNIST}}\\
DLM-SVDD (ours) & $.867$ & $.574$ & $.682$ & $.992$ & $\mathbf{.972}$ & $\mathbf{.983}$ \\
OCSDF with labels & $\mathbf{.888}$ & $\mathbf{.788}$ & $\mathbf{.840}$ & $.993$ & $.967$ & $.982$ \\
Binary classifier & $.853$ & $.632$ & $.747$ & $\mathbf{.994}$ & $.958$ & $.979$ \\
\midrule
\multicolumn{7}{@{}l}{\emph{CIFAR-10}}\\
DLM-SVDD (ours) & $.754$ & $\mathbf{.570}$ & $\mathbf{.658}$ & $.924$ & $\mathbf{.845}$ & $\mathbf{.887}$ \\
OCSDF with labels & $\mathbf{.756}$ & $.125$ & $.398$ & $.923$ & $.301$ & $.624$ \\
Binary classifier & $.755$ & $.349$ & $.552$ & $\mathbf{.928}$ & $.646$ & $.804$ \\
\midrule
\multicolumn{7}{@{}l}{\emph{CIFAR-100}}\\
DLM-SVDD (ours) & $\mathbf{.771}$ & $\mathbf{.566}$ & $\mathbf{.662}$ & $\mathbf{.889}$ & $\mathbf{.768}$ & $\mathbf{.830}$ \\
OCSDF with labels & $.726$ & $.116$ & $.366$ & $.829$ & $.161$ & $.465$ \\
Binary classifier & $.740$ & $.409$ & $.576$ & $.860$ & $.575$ & $.726$ \\
\bottomrule
\end{tabular}
\end{table}

\paragraph{Metrics at fixed operating points}
The certified AUROC averages over all thresholds. Table~\ref{tab:opoint} adds metrics for a detector that is used at one threshold. These are the certified decisions at the deployed threshold, the certified detection rate at a fixed false-positive rate, the attack success rate, and the median certified radius with the radius of a wrong decision set to zero.

At the deployed threshold, certified DLM-SVDD certifies the most anomalies at $72/255$ on all three datasets. At a false-positive rate of $5\%$, it has the highest certified detection rate at $36/255$ and $72/255$ on all three datasets. At $1\%$, it is the highest on CIFAR-10 and CIFAR-100 at these budgets, and OCSDF with labels is ahead on Fashion-MNIST. At the $1\%$ threshold, the false-positive rate of certified DLM-SVDD at $72/255$ is certified to stay at or below $0.037$ on every dataset, against up to $0.401$ for OCSDF with labels and $0.088$ for the binary classifier. Among the methods that use labeled anomalies, certified DLM-SVDD has the lowest attack success rate on every dataset. With the radius of a wrong decision set to zero, the median radius of OCSDF on CIFAR-10 falls from $1.499$ to $0.088$, and certified DLM-SVDD has the largest radius on CIFAR-10 and CIFAR-100.

\begin{table*}[t]
\caption{Metrics at fixed operating points. The column heads $0$, $36$, and $72$ give the budget $\eps$ in units of $1/255$. Normal and Anomalous: fraction of normal inputs and of anomalies with a certified correct decision at the deployed threshold. Detection: fraction of anomalies certified to stay above a threshold with a false-positive rate of $1\%$ or $5\%$ on clean test data. ASR: fraction of decisions changed by an attack within $\ell_2$ radius $2$. $\tilde R_{\mathrm{cert}}$: median certified radius of the attacked inputs, also with the radius of a wrong decision set to zero. The attack columns use every fifth class on CIFAR-100.}
\label{tab:opoint}
\centering
\footnotesize
\setlength{\tabcolsep}{4.5pt}
\begin{tabular}{@{}lccccccccccccc@{}}
\toprule
 & \multicolumn{2}{c}{Normal} & \multicolumn{2}{c}{Anomalous} & \multicolumn{3}{c}{Detection at $1\%$} & \multicolumn{3}{c}{Detection at $5\%$} & & \multicolumn{2}{c}{$\tilde R_{\mathrm{cert}}$} \\
\cmidrule(lr){2-3}\cmidrule(lr){4-5}\cmidrule(lr){6-8}\cmidrule(lr){9-11}\cmidrule(l){13-14}
Method & $0$ & $72$ & $0$ & $72$ & $0$ & $36$ & $72$ & $0$ & $36$ & $72$ & ASR & all & wrong${}=0$ \\
\midrule
\multicolumn{14}{@{}l}{\emph{Fashion-MNIST}}\\
DLM-SVDD (ours) & $.972$ & $.951$ & $.914$ & $.881$ & $.851$ & $.816$ & $.733$ & $.929$ & $.917$ & $.905$ & $.413$ & $0.986$ & $0.982$ \\
OCSDF & $1.000$ & $.999$ & $.200$ & $.160$ & $.468$ & $.428$ & $.391$ & $.609$ & $.580$ & $.549$ & $.296$ & $2.472$ & $1.530$ \\
OCSDF with labels & $.993$ & $.981$ & $.848$ & $.795$ & $.873$ & $.849$ & $.821$ & $.933$ & $.911$ & $.893$ & $.569$ & $1.234$ & $1.220$ \\
Binary classifier & $.970$ & $.864$ & $.927$ & $.817$ & $.867$ & $.793$ & $.690$ & $.942$ & $.910$ & $.865$ & $.898$ & $0.638$ & $0.636$ \\
\midrule
\multicolumn{14}{@{}l}{\emph{CIFAR-10}}\\
DLM-SVDD (ours) & $.857$ & $.791$ & $.694$ & $.604$ & $.255$ & $.166$ & $.118$ & $.484$ & $.435$ & $.385$ & $.789$ & $0.984$ & $0.853$ \\
OCSDF & $.929$ & $.901$ & $.086$ & $.065$ & $.041$ & $.020$ & $.010$ & $.144$ & $.090$ & $.057$ & $.483$ & $1.499$ & $0.088$ \\
OCSDF with labels & $.967$ & $.411$ & $.411$ & $.045$ & $.279$ & $.091$ & $.020$ & $.502$ & $.223$ & $.068$ & $1.000$ & $0.175$ & $0.123$ \\
Binary classifier & $.899$ & $.622$ & $.602$ & $.281$ & $.279$ & $.162$ & $.082$ & $.498$ & $.340$ & $.208$ & $.996$ & $0.292$ & $0.238$ \\
\midrule
\multicolumn{14}{@{}l}{\emph{CIFAR-100}}\\
DLM-SVDD (ours) & $.900$ & $.851$ & $.500$ & $.413$ & $.246$ & $.203$ & $.168$ & $.425$ & $.379$ & $.335$ & $.698$ & $1.058$ & $0.757$ \\
OCSDF & $.778$ & $.652$ & $.298$ & $.200$ & $.108$ & $.049$ & $.023$ & $.221$ & $.116$ & $.061$ & $.848$ & $0.583$ & $0.107$ \\
OCSDF with labels & $.799$ & $.422$ & $.414$ & $.183$ & $.170$ & $.061$ & $.024$ & $.313$ & $.132$ & $.057$ & $.865$ & $0.307$ & $0.112$ \\
Binary classifier & $.879$ & $.709$ & $.437$ & $.230$ & $.199$ & $.129$ & $.082$ & $.364$ & $.258$ & $.176$ & $.959$ & $0.433$ & $0.243$ \\
\bottomrule
\end{tabular}
\end{table*}

\endgroup

\end{document}